\documentclass{article}
\usepackage[final]{nips_2018}
\usepackage[utf8]{inputenc}
\usepackage[T1]{fontenc}
\usepackage{amsmath,amssymb,amsfonts,nicefrac}
\usepackage{microtype}
\usepackage{graphicx}
\usepackage{xcolor}
\usepackage{booktabs,multirow,tabularx,makecell}
\usepackage{enumitem}
\usepackage{url}
\usepackage[hidelinks]{hyperref}
\graphicspath{{figures/}}
\setcitestyle{numbers,square,sort&compress}
\input{macros}

\newcommand{\nPassOneBaseFour}{0.166}

\newcommand{\nPassSixteenBaseFour}{0.435}

\newcommand{\nPassOneTwentyEightBaseFour}{0.587}

\newcommand{\nPassTwoFiftySixBaseFour}{0.640}

\newcommand{\nPassTenTwentyFourBaseFour}{0.743}

\newcommand{\nNoiseFloorBaseFour}{21.4}

\newcommand{\nPassOneBaseFourStr}{0.100}

\newcommand{\nNoiseFloorBaseFourStr}{21.5}

\newcommand{\nTruncBaseFour}{17\%}

\newcommand{\nPassOneMainFour}{0.422}

\newcommand{\nPassSixteenMainFour}{0.640}

\newcommand{\nPassOneTwentyEightMainFour}{0.768}

\newcommand{\nPassTwoFiftySixMainFour}{0.802}

\newcommand{\nPassFiveTwelveMainFour}{0.833}

\newcommand{\nPassTenTwentyFourMainFour}{0.862}

\newcommand{\nDiffOneMainFour}{\ensuremath{+}0.256}

\newcommand{\nDiffOneTwentyEightMainFour}{\ensuremath{+}0.181}

\newcommand{\nAheadToMainFour}{1024}

\newcommand{\nBehindFromMainFour}{none}

\newcommand{\nGainedMainFour}{62}

\newcommand{\nLostMainFour}{11}

\newcommand{\nAboveLuckPriorMainFour}{\ensuremath{+}0.310}

\newcommand{\nPassOneMainFourStr}{0.422}

\newcommand{\nTruncMainFour}{56\%}

\newcommand{\nPassOneMainSOneFour}{0.380}

\newcommand{\nPassSixteenMainSOneFour}{0.589}

\newcommand{\nPassOneTwentyEightMainSOneFour}{0.706}

\newcommand{\nPassTenTwentyFourMainSOneFour}{0.808}

\newcommand{\nAheadToMainSOneFour}{1024}

\newcommand{\nBehindFromMainSOneFour}{none}

\newcommand{\nGainedMainSOneFour}{45}

\newcommand{\nLostMainSOneFour}{23}

\newcommand{\nPassOneMainSOneFourStr}{0.380}

\newcommand{\nTruncMainSOneFour}{60\%}

\newcommand{\nPassOneBaseTOneFour}{0.124}

\newcommand{\nPassSixteenBaseTOneFour}{0.457}

\newcommand{\nPassOneTwentyEightBaseTOneFour}{0.684}

\newcommand{\nPassTenTwentyFourBaseTOneFour}{0.875}

\newcommand{\nNoiseFloorBaseTOneFour}{18.4}

\newcommand{\nPassOneBaseTOneFourStr}{0.083}

\newcommand{\nTruncBaseTOneFour}{13\%}

\newcommand{\nPassOneMainTOneFour}{0.417}

\newcommand{\nPassSixteenMainTOneFour}{0.696}

\newcommand{\nPassOneTwentyEightMainTOneFour}{0.849}

\newcommand{\nPassTenTwentyFourMainTOneFour}{0.935}

\newcommand{\nAheadToMainTOneFour}{1024}

\newcommand{\nBehindFromMainTOneFour}{none}

\newcommand{\nGainedMainTOneFour}{24}

\newcommand{\nLostMainTOneFour}{6}

\newcommand{\nPassOneMainTOneFourStr}{0.417}

\newcommand{\nTruncMainTOneFour}{56\%}

\newcommand{\nPassOneMainSOneTOneFour}{0.383}

\newcommand{\nPassSixteenMainSOneTOneFour}{0.655}

\newcommand{\nPassOneTwentyEightMainSOneTOneFour}{0.811}

\newcommand{\nPassTenTwentyFourMainSOneTOneFour}{0.903}

\newcommand{\nAheadToMainSOneTOneFour}{1024}

\newcommand{\nBehindFromMainSOneTOneFour}{none}

\newcommand{\nGainedMainSOneTOneFour}{19}

\newcommand{\nLostMainSOneTOneFour}{13}

\newcommand{\nPassOneMainSOneTOneFourStr}{0.383}

\newcommand{\nTruncMainSOneTOneFour}{60\%}

\newcommand{\nPassOneDirBaseFour}{0.025}

\newcommand{\nPassSixteenDirBaseFour}{0.166}

\newcommand{\nPassOneTwentyEightDirBaseFour}{0.285}

\newcommand{\nPassTenTwentyFourDirBaseFour}{0.360}

\newcommand{\nNoiseFloorDirBaseFour}{9.0}

\newcommand{\nPassOneDirBaseThree}{0.121}

\newcommand{\nPassSixteenDirBaseThree}{0.481}

\newcommand{\nPassOneTwentyEightDirBaseThree}{0.613}

\newcommand{\nPassTenTwentyFourDirBaseThree}{0.657}

\newcommand{\nNoiseFloorDirBaseThree}{0.9}

\newcommand{\nPassOneDirBaseFourStr}{0.025}

\newcommand{\nTruncDirBaseFour}{0\%}

\newcommand{\nPassOneDirBaseThreeStr}{0.121}

\newcommand{\nTruncDirBaseThree}{0\%}

\newcommand{\nPassOneDirFour}{0.117}

\newcommand{\nPassSixteenDirFour}{0.134}

\newcommand{\nPassOneTwentyEightDirFour}{0.139}

\newcommand{\nPassTenTwentyFourDirFour}{0.140}

\newcommand{\nAheadToDirFour}{5}

\newcommand{\nBehindFromDirFour}{18}

\newcommand{\nGainedDirFour}{6}

\newcommand{\nLostDirFour}{125}

\newcommand{\nAboveLuckPriorDirFour}{\ensuremath{-}0.050}

\newcommand{\nPassOneDirThree}{0.471}

\newcommand{\nPassSixteenDirThree}{0.493}

\newcommand{\nPassOneTwentyEightDirThree}{0.498}

\newcommand{\nPassTenTwentyFourDirThree}{0.498}

\newcommand{\nAheadToDirThree}{10}

\newcommand{\nBehindFromDirThree}{44}

\newcommand{\nGainedDirThree}{11}

\newcommand{\nLostDirThree}{51}

\newcommand{\nPassOneDirFourStr}{0.117}

\newcommand{\nTruncDirFour}{0\%}

\newcommand{\nPassOneDirThreeStr}{0.471}

\newcommand{\nTruncDirThree}{0\%}

\newcommand{\nPassOneDirSOneFour}{0.131}

\newcommand{\nPassSixteenDirSOneFour}{0.142}

\newcommand{\nPassOneTwentyEightDirSOneFour}{0.144}

\newcommand{\nPassTenTwentyFourDirSOneFour}{0.144}

\newcommand{\nAheadToDirSOneFour}{6}

\newcommand{\nBehindFromDirSOneFour}{21}

\newcommand{\nGainedDirSOneFour}{9}

\newcommand{\nLostDirSOneFour}{126}

\newcommand{\nPassOneDirSOneThree}{0.428}

\newcommand{\nPassSixteenDirSOneThree}{0.444}

\newcommand{\nPassOneTwentyEightDirSOneThree}{0.445}

\newcommand{\nPassTenTwentyFourDirSOneThree}{0.445}

\newcommand{\nAheadToDirSOneThree}{5}

\newcommand{\nBehindFromDirSOneThree}{28}

\newcommand{\nGainedDirSOneThree}{23}

\newcommand{\nLostDirSOneThree}{76}

\newcommand{\nPassOneDirSOneFourStr}{0.131}

\newcommand{\nTruncDirSOneFour}{0\%}

\newcommand{\nPassOneDirSOneThreeStr}{0.428}

\newcommand{\nTruncDirSOneThree}{0\%}

\newcommand{\nPassOneDirBaseTOneFour}{0.022}

\newcommand{\nPassSixteenDirBaseTOneFour}{0.202}

\newcommand{\nPassOneTwentyEightDirBaseTOneFour}{0.394}

\newcommand{\nPassTenTwentyFourDirBaseTOneFour}{0.524}

\newcommand{\nNoiseFloorDirBaseTOneFour}{21.1}

\newcommand{\nPassOneDirBaseTOneFourStr}{0.021}

\newcommand{\nTruncDirBaseTOneFour}{0\%}

\newcommand{\nPassOneDirTOneFour}{0.117}

\newcommand{\nPassSixteenDirTOneFour}{0.150}

\newcommand{\nPassOneTwentyEightDirTOneFour}{0.173}

\newcommand{\nPassTenTwentyFourDirTOneFour}{0.196}

\newcommand{\nAheadToDirTOneFour}{6}

\newcommand{\nBehindFromDirTOneFour}{14}

\newcommand{\nGainedDirTOneFour}{0}

\newcommand{\nLostDirTOneFour}{180}

\newcommand{\nPassOneDirTOneFourStr}{0.117}

\newcommand{\nTruncDirTOneFour}{0\%}

\newcommand{\nPassOneDirSOneTOneFour}{0.129}

\newcommand{\nPassSixteenDirSOneTOneFour}{0.152}

\newcommand{\nPassOneTwentyEightDirSOneTOneFour}{0.166}

\newcommand{\nPassTenTwentyFourDirSOneTOneFour}{0.179}

\newcommand{\nAheadToDirSOneTOneFour}{6}

\newcommand{\nBehindFromDirSOneTOneFour}{14}

\newcommand{\nGainedDirSOneTOneFour}{0}

\newcommand{\nLostDirSOneTOneFour}{190}

\newcommand{\nPassOneDirSOneTOneFourStr}{0.129}

\newcommand{\nTruncDirSOneTOneFour}{0\%}

\newcommand{\nDiffOneMainAdvFour}{\ensuremath{+}0.297}

\newcommand{\nDiffOneTwentyEightMainAdvFour}{\ensuremath{+}0.083}

\newcommand{\nAheadToMainAdvFour}{325}

\newcommand{\nBehindFromMainAdvFour}{none}

\newcommand{\nPassOneLongSTwoTOneEndFour}{0.501}

\newcommand{\nPassSixteenLongSTwoTOneEndFour}{0.699}

\newcommand{\nPassOneTwentyEightLongSTwoTOneEndFour}{0.801}

\newcommand{\nAheadToLongSTwoTOneEndFour}{423}

\newcommand{\nBehindFromLongSTwoTOneEndFour}{none}

\newcommand{\nPassOneLongSTwoTOneEndFourStr}{0.501}

\newcommand{\nTruncLongSTwoTOneEndFour}{47\%}

\newcommand{\nPassOneLongSThreeTOneEndFour}{0.564}

\newcommand{\nPassSixteenLongSThreeTOneEndFour}{0.790}

\newcommand{\nPassOneTwentyEightLongSThreeTOneEndFour}{0.871}

\newcommand{\nAheadToLongSThreeTOneEndFour}{512}

\newcommand{\nBehindFromLongSThreeTOneEndFour}{none}

\newcommand{\nPassOneLongSThreeTOneEndFourStr}{0.564}

\newcommand{\nTruncLongSThreeTOneEndFour}{42\%}

\newcommand{\nPassOneLongSFourTOneEndFour}{0.438}

\newcommand{\nPassSixteenLongSFourTOneEndFour}{0.698}

\newcommand{\nPassOneTwentyEightLongSFourTOneEndFour}{0.805}

\newcommand{\nAheadToLongSFourTOneEndFour}{450}

\newcommand{\nBehindFromLongSFourTOneEndFour}{none}

\newcommand{\nPassOneLongSFourTOneEndFourStr}{0.438}

\newcommand{\nTruncLongSFourTOneEndFour}{51\%}

\newcommand{\nPriorTwoFiftySixFour}{0.741}

\newcommand{\nGreedyTwoFiftySixFour}{0.982}

\newcommand{\nPriorFiveTwelveFour}{0.854}

\newcommand{\nProblemsFour}{500}

\newcommand{\nProblemsThree}{245}

\newcommand{\nProblemsAll}{745}

\newcommand{\nPassOneRangeReasonFour}{0.380--0.422}

\newcommand{\nPassOneTwentyEightRangeReasonFour}{0.707--0.768}

\newcommand{\nSeedDiffOneTwentyEightReasonFour}{\ensuremath{+}0.145}

\newcommand{\nAheadToRangeReasonFour}{128}

\newcommand{\nBehindFromRangeReasonFour}{none}

\newcommand{\nAblGFourOneReasonFour}{\ensuremath{+}0.029}

\newcommand{\nAblGFourOneTwentyEightReasonFour}{\ensuremath{-}0.036}

\newcommand{\nAblVerdictGFourOneTwentyEightReasonFour}{not resolved}

\newcommand{\nAblGSixteenOneReasonFour}{\ensuremath{+}0.024}

\newcommand{\nAblGSixteenOneTwentyEightReasonFour}{\ensuremath{-}0.047}
\newcommand{\nAblGSixteenOneTwentyEightReasonFourCI}{[\ensuremath{-}0.122, \ensuremath{+}0.028]}
\newcommand{\nAblVerdictGSixteenOneTwentyEightReasonFour}{not resolved}

\newcommand{\nAblBetaOneOneReasonFour}{\ensuremath{-}0.008}

\newcommand{\nAblBetaOneOneTwentyEightReasonFour}{\ensuremath{-}0.018}

\newcommand{\nAblVerdictBetaOneOneTwentyEightReasonFour}{not resolved}

\newcommand{\nAblBetaFourOneReasonFour}{\ensuremath{-}0.074}

\newcommand{\nAblBetaFourOneTwentyEightReasonFour}{\ensuremath{-}0.079}
\newcommand{\nAblBetaFourOneTwentyEightReasonFourCI}{[\ensuremath{-}0.154, \ensuremath{-}0.004]}
\newcommand{\nAblVerdictBetaFourOneTwentyEightReasonFour}{arm lower}

\newcommand{\nAblDapoOneReasonFour}{\ensuremath{+}0.011}

\newcommand{\nAblDapoOneTwentyEightReasonFour}{\ensuremath{+}0.015}

\newcommand{\nAblVerdictDapoOneTwentyEightReasonFour}{not resolved}

\newcommand{\nPassOneRangeReasonTOnePooledFour}{0.383--0.417}

\newcommand{\nPassOneTwentyEightRangeReasonTOnePooledFour}{0.811--0.849}

\newcommand{\nAheadToRangeReasonTOnePooledFour}{512}

\newcommand{\nBehindFromRangeReasonTOnePooledFour}{none}

\newcommand{\nSeedsDirect}{5}

\newcommand{\nPassOneRangeDirectFour}{0.110--0.131}

\newcommand{\nPassOneTwentyEightRangeDirectFour}{0.137--0.144}

\newcommand{\nSeedsCrossoverDirectFour}{5}

\newcommand{\nAheadToRangeDirectFour}{5--6}

\newcommand{\nBehindFromRangeDirectFour}{17--20}

\newcommand{\nLateBootLateFreshFour}{\ensuremath{+}0.055}

\newcommand{\nLateBootLateMainFour}{\ensuremath{-}0.015}

\newcommand{\nConfReasonPassOne}{\ensuremath{+}0.232}
\newcommand{\nConfReasonPassOneCI}{[\ensuremath{+}0.206, \ensuremath{+}0.259]}
\newcommand{\nConfReasonPassOneP}{\ensuremath{<}0.001}

\newcommand{\nConfReasonPassOneHolm}{\ensuremath{<}0.001}

\newcommand{\nConfReasonPassOneS}{5}

\newcommand{\nConfReasonOneTwentyEight}{\ensuremath{+}0.145}
\newcommand{\nConfReasonOneTwentyEightCI}{[\ensuremath{+}0.111, \ensuremath{+}0.180]}
\newcommand{\nConfReasonOneTwentyEightP}{\ensuremath{<}0.001}

\newcommand{\nConfReasonOneTwentyEightHolm}{\ensuremath{<}0.001}

\newcommand{\nConfReasonOneTwentyEightS}{5}

\newcommand{\nConfReasonOneTwentyEightTOne}{\ensuremath{+}0.145}
\newcommand{\nConfReasonOneTwentyEightTOneCI}{[\ensuremath{+}0.119, \ensuremath{+}0.172]}
\newcommand{\nConfReasonOneTwentyEightTOneP}{\ensuremath{<}0.001}

\newcommand{\nConfReasonOneTwentyEightTOneHolm}{\ensuremath{<}0.001}

\newcommand{\nConfReasonOneTwentyEightTOneS}{5}

\newcommand{\nConfReasonFiveTwelveTOne}{\ensuremath{+}0.074}
\newcommand{\nConfReasonFiveTwelveTOneCI}{[\ensuremath{+}0.051, \ensuremath{+}0.096]}
\newcommand{\nConfReasonFiveTwelveTOneP}{\ensuremath{<}0.001}

\newcommand{\nConfReasonFiveTwelveTOneHolm}{\ensuremath{<}0.001}

\newcommand{\nConfReasonFiveTwelveTOneS}{5}

\newcommand{\nConfReasonLate}{\ensuremath{+}0.065}
\newcommand{\nConfReasonLateCI}{[\ensuremath{-}0.063, \ensuremath{+}0.194]}
\newcommand{\nConfReasonLateP}{0.161}

\newcommand{\nConfReasonLateHolm}{0.321}

\newcommand{\nConfReasonLateS}{3}

\newcommand{\nConfDirectPassOne}{\ensuremath{+}0.096}
\newcommand{\nConfDirectPassOneCI}{[\ensuremath{+}0.074, \ensuremath{+}0.118]}
\newcommand{\nConfDirectPassOneP}{\ensuremath{<}0.001}

\newcommand{\nConfDirectPassOneHolm}{\ensuremath{<}0.001}

\newcommand{\nConfDirectPassOneS}{5}

\newcommand{\nConfDirectOneTwentyEight}{\ensuremath{-}0.144}
\newcommand{\nConfDirectOneTwentyEightCI}{[\ensuremath{-}0.175, \ensuremath{-}0.113]}
\newcommand{\nConfDirectOneTwentyEightP}{\ensuremath{<}0.001}

\newcommand{\nConfDirectOneTwentyEightHolm}{\ensuremath{<}0.001}

\newcommand{\nConfDirectOneTwentyEightS}{5}

\newcommand{\nConfDirectOneTwentyEightTOne}{\ensuremath{-}0.223}
\newcommand{\nConfDirectOneTwentyEightTOneCI}{[\ensuremath{-}0.252, \ensuremath{-}0.193]}
\newcommand{\nConfDirectOneTwentyEightTOneP}{\ensuremath{<}0.001}

\newcommand{\nConfDirectOneTwentyEightTOneHolm}{\ensuremath{<}0.001}

\newcommand{\nConfDirectOneTwentyEightTOneS}{5}

\newcommand{\nConfDirectLate}{\ensuremath{+}0.024}
\newcommand{\nConfDirectLateCI}{[\ensuremath{-}0.028, \ensuremath{+}0.075]}
\newcommand{\nConfDirectLateP}{0.189}

\newcommand{\nConfDirectLateHolm}{0.321}

\newcommand{\nConfDirectLateS}{3}

\newcommand{\nReachModelOnlyMainFourStr}{75}

\newcommand{\nReachBaseOnlyMainFourStr}{10}

\newcommand{\nReachBothMainFourStr}{369}

\newcommand{\nReachNeitherMainFourStr}{46}

\newcommand{\nReachBhModelOnlyMainFourStr}{49}

\newcommand{\nReachBhBaseOnlyMainFourStr}{0}

\newcommand{\nReachRatioAboveOneMainFourStr}{49}

\newcommand{\nReachCertifiedLossesMainFourStr}{0}

\newcommand{\nReachNMain}{2048}

\newcommand{\nReachModelOnlyMainTOneFourStr}{35}

\newcommand{\nReachBaseOnlyMainTOneFourStr}{5}

\newcommand{\nReachBothMainTOneFourStr}{439}

\newcommand{\nReachNeitherMainTOneFourStr}{21}

\newcommand{\nReachBhModelOnlyMainTOneFourStr}{27}

\newcommand{\nReachBhBaseOnlyMainTOneFourStr}{0}

\newcommand{\nReachRatioAboveOneMainTOneFourStr}{27}

\newcommand{\nReachNMainTOne}{2048}

\newcommand{\nReachModelOnlyMainSOneFourStr}{56}

\newcommand{\nReachBaseOnlyMainSOneFourStr}{20}

\newcommand{\nReachBothMainSOneFourStr}{359}

\newcommand{\nReachNeitherMainSOneFourStr}{65}

\newcommand{\nReachBhModelOnlyMainSOneFourStr}{33}

\newcommand{\nReachBhBaseOnlyMainSOneFourStr}{3}

\newcommand{\nReachRatioAboveOneMainSOneFourStr}{33}

\newcommand{\nReachNMainSOne}{2048}

\newcommand{\nReachModelOnlyMainSOneTOneFourStr}{29}

\newcommand{\nReachBaseOnlyMainSOneTOneFourStr}{11}

\newcommand{\nReachBothMainSOneTOneFourStr}{433}

\newcommand{\nReachNeitherMainSOneTOneFourStr}{27}

\newcommand{\nReachBhModelOnlyMainSOneTOneFourStr}{16}

\newcommand{\nReachBhBaseOnlyMainSOneTOneFourStr}{1}

\newcommand{\nReachRatioAboveOneMainSOneTOneFourStr}{16}

\newcommand{\nReachNMainSOneTOne}{2048}

\newcommand{\nReachModelOnlyDirFour}{6}

\newcommand{\nReachBaseOnlyDirFour}{125}

\newcommand{\nReachModelOnlyDirFourStr}{6}

\newcommand{\nReachBaseOnlyDirFourStr}{125}

\newcommand{\nReachBothDirFourStr}{64}

\newcommand{\nReachNeitherDirFourStr}{305}

\newcommand{\nReachBhModelOnlyDirFourStr}{6}

\newcommand{\nReachBhBaseOnlyDirFourStr}{98}

\newcommand{\nReachRatioAboveOneDirFourStr}{6}

\newcommand{\nReachNDir}{2048}

\newcommand{\nReachModelOnlyDirTOneFourStr}{0}

\newcommand{\nReachBaseOnlyDirTOneFourStr}{180}

\newcommand{\nReachBothDirTOneFourStr}{103}

\newcommand{\nReachNeitherDirTOneFourStr}{217}

\newcommand{\nReachBhModelOnlyDirTOneFourStr}{0}

\newcommand{\nReachBhBaseOnlyDirTOneFourStr}{106}

\newcommand{\nReachRatioAboveOneDirTOneFourStr}{0}

\newcommand{\nReachNDirTOne}{2048}

\newcommand{\nSetESevenProblems}{131}

\newcommand{\nSetXFourReasonProblems}{31}

\newcommand{\nSetXFourDirectProblems}{150}

\newcommand{\nSetXFourDirectBaseSolved}{149}

\newcommand{\nSetXFourDirectDirectLostFourHundredSolved}{0}

\newcommand{\nSetESevenBaseSolvedStr}{74}

\newcommand{\nSetESevenMainGainedFourHundredSolvedStr}{119}

\newcommand{\nSetESevenMainGainedFourHundredModelOnlyStr}{54}

\newcommand{\nSetESevenMainGainedFourHundredBaseOnlyStr}{9}

\newcommand{\nSetESevenMainGainedFourHundredNeitherStr}{3}

\newcommand{\nSetXFourReasonBaseSolvedStr}{31}

\newcommand{\nSetXFourReasonMainLostFourHundredSolvedStr}{31}

\newcommand{\nSetXFourReasonMainLostFourHundredModelOnlyStr}{0}

\newcommand{\nSetXFourReasonMainLostFourHundredBaseOnlyStr}{0}

\newcommand{\nSetXFourReasonMainLostFourHundredNeitherStr}{0}

\newcommand{\nSetXFourReasonMainSOneLostFourHundredSolvedStr}{25}

\newcommand{\nSetXFourReasonMainSOneLostFourHundredModelOnlyStr}{0}

\newcommand{\nSetXFourReasonMainSOneLostFourHundredBaseOnlyStr}{6}

\newcommand{\nSetXFourReasonMainSOneLostFourHundredNeitherStr}{0}

\newcommand{\nSetXFourDirectBaseSolvedStr}{149}

\newcommand{\nSetXFourDirectDirectLostFourHundredSolvedStr}{0}

\newcommand{\nSetXFourDirectDirectLostFourHundredModelOnlyStr}{0}

\newcommand{\nSetXFourDirectDirectLostFourHundredBaseOnlyStr}{149}

\newcommand{\nSetXFourDirectDirectLostFourHundredNeitherStr}{1}

\newcommand{\nOwnCovChangeDirThreeStr}{\ensuremath{+}0.302}
\newcommand{\nOwnCovChangeDirThreeStrCI}{[\ensuremath{+}0.233, \ensuremath{+}0.371]}
\newcommand{\nOwnCovChangeDirSOneThreeStr}{\ensuremath{+}0.249}
\newcommand{\nOwnCovChangeDirSOneThreeStrCI}{[\ensuremath{+}0.171, \ensuremath{+}0.327]}

\newcommand{\nLiftPriorDirBaseFourStr}{2.28}

\newcommand{\nModalCorrectDirBaseFourStr}{0.038}

\newcommand{\nModalShareDirBaseFourStr}{0.23}

\newcommand{\nLiftOwnDirBaseThreeStr}{1.06}

\newcommand{\nLiftPriorDirFourStr}{7.27}

\newcommand{\nModalCorrectDirFourStr}{0.120}

\newcommand{\nModalShareDirFourStr}{0.94}

\newcommand{\nLiftOwnDirThreeStr}{1.81}
\newcommand{\nLiftOwnDirThreeStrCI}{[1.67, 1.98]}

\newcommand{\nLiftOwnDirSOneThreeStr}{1.93}
\newcommand{\nLiftOwnDirSOneThreeStrCI}{[1.75, 2.12]}

\newcommand{\nNllMainFourHundredFour}{\ensuremath{+}0.256}

\newcommand{\nSwapSBaseFour}{0.096}

\newcommand{\nSwapSMainFour}{0.221}

\newcommand{\nSwapSMainSOneFour}{0.285}

\newcommand{\nSwapSDirBaseFour}{0.218}

\newcommand{\nSwapSDirFour}{0.345}

\newcommand{\nCandsBase}{3.4}

\newcommand{\nFirstHitRateBase}{0.061}

\newcommand{\nNoCandBase}{0.110}

\newcommand{\nPHitBase}{0.176}

\newcommand{\nCorrFinBase}{0.20}

\newcommand{\nSelectionBase}{0.94}

\newcommand{\nTruncSearchBase}{17\%}

\newcommand{\nCandsBaseTOne}{3.7}

\newcommand{\nFirstHitRateBaseTOne}{0.044}

\newcommand{\nPHitBaseTOne}{0.148}

\newcommand{\nCorrFinBaseTOne}{0.14}

\newcommand{\nSelectionBaseTOne}{0.85}

\newcommand{\nTruncSearchBaseTOne}{13\%}

\newcommand{\nCandsMainFifty}{5.8}

\newcommand{\nFirstHitRateMainFifty}{0.073}

\newcommand{\nPHitMainFifty}{0.302}

\newcommand{\nCorrFinMainFifty}{0.87}

\newcommand{\nSelectionMainFifty}{0.97}

\newcommand{\nTruncSearchMainFifty}{66\%}

\newcommand{\nCandsMainTwoHundred}{9.4}

\newcommand{\nFirstHitRateMainTwoHundred}{0.083}

\newcommand{\nPHitMainTwoHundred}{0.376}

\newcommand{\nCorrFinMainTwoHundred}{0.94}

\newcommand{\nSelectionMainTwoHundred}{0.95}

\newcommand{\nTruncSearchMainTwoHundred}{62\%}

\newcommand{\nCandsMainFourHundred}{12.3}

\newcommand{\nFirstHitRateMainFourHundred}{0.076}

\newcommand{\nNoCandMainFourHundred}{0.001}

\newcommand{\nPHitMainFourHundred}{0.432}

\newcommand{\nCorrFinMainFourHundred}{0.96}

\newcommand{\nSelectionMainFourHundred}{0.98}

\newcommand{\nTruncSearchMainFourHundred}{56\%}

\newcommand{\nCandsMainSOneFourHundred}{8.3}

\newcommand{\nFirstHitRateMainSOneFourHundred}{0.078}

\newcommand{\nNoCandMainSOneFourHundred}{0.000}

\newcommand{\nPHitMainSOneFourHundred}{0.402}

\newcommand{\nCorrFinMainSOneFourHundred}{0.96}

\newcommand{\nSelectionMainSOneFourHundred}{0.95}

\newcommand{\nTruncSearchMainSOneFourHundred}{60\%}

\newcommand{\nCandsLongSTwoThirtyTwoHundred}{11.2}

\newcommand{\nFirstHitRateLongSTwoThirtyTwoHundred}{0.066}

\newcommand{\nPHitLongSTwoThirtyTwoHundred}{0.507}

\newcommand{\nCorrFinLongSTwoThirtyTwoHundred}{0.95}

\newcommand{\nSelectionLongSTwoThirtyTwoHundred}{0.97}

\newcommand{\nTruncSearchLongSTwoThirtyTwoHundred}{48\%}

\newcommand{\nCandsLongSThreeThirtyTwoHundred}{8.6}

\newcommand{\nFirstHitRateLongSThreeThirtyTwoHundred}{0.083}

\newcommand{\nPHitLongSThreeThirtyTwoHundred}{0.571}

\newcommand{\nCorrFinLongSThreeThirtyTwoHundred}{0.98}

\newcommand{\nSelectionLongSThreeThirtyTwoHundred}{0.99}

\newcommand{\nTruncSearchLongSThreeThirtyTwoHundred}{42\%}

\newcommand{\nCandsLongSFourThirtyTwoHundred}{11.0}

\newcommand{\nFirstHitRateLongSFourThirtyTwoHundred}{0.111}

\newcommand{\nPHitLongSFourThirtyTwoHundred}{0.455}

\newcommand{\nCorrFinLongSFourThirtyTwoHundred}{0.88}

\newcommand{\nSelectionLongSFourThirtyTwoHundred}{0.97}

\newcommand{\nTruncSearchLongSFourThirtyTwoHundred}{50\%}

\newcommand{\nCandsBetaZeroPtZeroFourFourHundred}{5.8}

\newcommand{\nFirstHitRateBetaZeroPtZeroFourFourHundred}{0.079}

\newcommand{\nPHitBetaZeroPtZeroFourFourHundred}{0.327}

\newcommand{\nCorrFinBetaZeroPtZeroFourFourHundred}{0.85}

\newcommand{\nSelectionBetaZeroPtZeroFourFourHundred}{0.98}

\newcommand{\nTruncSearchBetaZeroPtZeroFourFourHundred}{62\%}

\newcommand{\nCandsDapoFourHundred}{7.9}

\newcommand{\nFirstHitRateDapoFourHundred}{0.122}

\newcommand{\nPHitDapoFourHundred}{0.420}

\newcommand{\nCorrFinDapoFourHundred}{0.98}

\newcommand{\nSelectionDapoFourHundred}{0.94}

\newcommand{\nTruncSearchDapoFourHundred}{60\%}

\newcommand{\nCandsLenOneTwentyEightLOneKFourHundred}{4.7}

\newcommand{\nFirstHitRateLenOneTwentyEightLOneKFourHundred}{0.106}

\newcommand{\nPHitLenOneTwentyEightLOneKFourHundred}{0.337}

\newcommand{\nCorrFinLenOneTwentyEightLOneKFourHundred}{0.43}

\newcommand{\nSelectionLenOneTwentyEightLOneKFourHundred}{0.99}

\newcommand{\nTruncSearchLenOneTwentyEightLOneKFourHundred}{21\%}

\newcommand{\nCandsLenTwoKLOneKFourHundred}{8.5}

\newcommand{\nFirstHitRateLenTwoKLOneKFourHundred}{0.098}

\newcommand{\nPHitLenTwoKLOneKFourHundred}{0.372}

\newcommand{\nCorrFinLenTwoKLOneKFourHundred}{0.98}

\newcommand{\nSelectionLenTwoKLOneKFourHundred}{0.96}

\newcommand{\nTruncSearchLenTwoKLOneKFourHundred}{64\%}

\newcommand{\nCandsBasePersist}{3.8}

\newcommand{\nFirstHitRateBasePersist}{0.060}

\newcommand{\nPHitBasePersist}{0.187}

\newcommand{\nCorrFinBasePersist}{0.22}

\newcommand{\nSelectionBasePersist}{0.94}

\newcommand{\nTruncSearchBasePersist}{21\%}

\newcommand{\nCandsBaseShot}{1.4}

\newcommand{\nFirstHitRateBaseShot}{0.056}

\newcommand{\nPHitBaseShot}{0.076}

\newcommand{\nCorrFinBaseShot}{0.08}

\newcommand{\nSelectionBaseShot}{0.94}

\newcommand{\nTruncSearchBaseShot}{5\%}

\newcommand{\nCandsDirectBase}{0.6}

\newcommand{\nFirstHitRateDirectBase}{0.038}

\newcommand{\nPHitDirectBase}{0.024}

\newcommand{\nCorrFinDirectBase}{0.02}

\newcommand{\nSelectionDirectBase}{1.00}

\newcommand{\nTruncSearchDirectBase}{0\%}

\newcommand{\nCandsDirectFourHundred}{1.0}

\newcommand{\nFirstHitRateDirectFourHundred}{0.119}

\newcommand{\nNoCandDirectFourHundred}{0.011}

\newcommand{\nPHitDirectFourHundred}{0.118}

\newcommand{\nCorrFinDirectFourHundred}{0.12}

\newcommand{\nSelectionDirectFourHundred}{1.00}

\newcommand{\nTruncSearchDirectFourHundred}{0\%}

\newcommand{\nCandsQSeventeenBase}{6.3}

\newcommand{\nFirstHitRateQSeventeenBase}{0.093}

\newcommand{\nPHitQSeventeenBase}{0.335}

\newcommand{\nCorrFinQSeventeenBase}{0.90}

\newcommand{\nSelectionQSeventeenBase}{0.95}

\newcommand{\nTruncSearchQSeventeenBase}{65\%}

\newcommand{\nCandsQSeventeenMainFourHundred}{10.1}

\newcommand{\nFirstHitRateQSeventeenMainFourHundred}{0.062}

\newcommand{\nPHitQSeventeenMainFourHundred}{0.484}

\newcommand{\nCorrFinQSeventeenMainFourHundred}{0.98}

\newcommand{\nSelectionQSeventeenMainFourHundred}{0.98}

\newcommand{\nTruncSearchQSeventeenMainFourHundred}{51\%}

\newcommand{\nCandsQSeventeenMainSOneFourHundred}{8.0}

\newcommand{\nFirstHitRateQSeventeenMainSOneFourHundred}{0.139}

\newcommand{\nPHitQSeventeenMainSOneFourHundred}{0.480}

\newcommand{\nCorrFinQSeventeenMainSOneFourHundred}{0.95}

\newcommand{\nSelectionQSeventeenMainSOneFourHundred}{0.96}

\newcommand{\nTruncSearchQSeventeenMainSOneFourHundred}{51\%}

\newcommand{\nCandsQSeventeenDirectBase}{0.5}

\newcommand{\nFirstHitRateQSeventeenDirectBase}{0.091}

\newcommand{\nPHitQSeventeenDirectBase}{0.042}

\newcommand{\nCorrFinQSeventeenDirectBase}{0.01}

\newcommand{\nSelectionQSeventeenDirectBase}{0.00}

\newcommand{\nTruncSearchQSeventeenDirectBase}{100\%}

\newcommand{\nCandsQSeventeenDirectFourHundred}{1.0}

\newcommand{\nFirstHitRateQSeventeenDirectFourHundred}{0.281}

\newcommand{\nPHitQSeventeenDirectFourHundred}{0.268}

\newcommand{\nCorrFinQSeventeenDirectFourHundred}{0.90}

\newcommand{\nSelectionQSeventeenDirectFourHundred}{1.00}

\newcommand{\nTruncSearchQSeventeenDirectFourHundred}{71\%}

\newcommand{\nCandsRange}{8.3--12.3}

\newcommand{\nFirstHitRateRange}{0.069--0.095}

\newcommand{\nTruncSearchRange}{56\%--60\%}

\newcommand{\nCorrFinRange}{0.95--0.98}

\newcommand{\nDecFormat}{0.02}

\newcommand{\nDecFormatShare}{2\%}

\newcommand{\nDecPersistence}{0.77}

\newcommand{\nDecPersistenceShare}{88\%}

\newcommand{\nDecProposal}{0.08}

\newcommand{\nDecProposalShare}{10\%}

\newcommand{\nHTwoShareMainFourHundred}{\ensuremath{-}0.25}
\newcommand{\nHTwoShareMainFourHundredCI}{[\ensuremath{-}0.35, \ensuremath{-}0.16]}
\newcommand{\nHTwoShareMainSOneFourHundred}{\ensuremath{-}0.57}
\newcommand{\nHTwoShareMainSOneFourHundredCI}{[\ensuremath{-}0.69, \ensuremath{-}0.46]}

\newcommand{\nFirstHitRelOne}{\ensuremath{+}34.4\%}

\newcommand{\nFirstHitRelFour}{\ensuremath{+}14.7\%}

\newcommand{\nCandsBaseVOne}{3.1}

\newcommand{\nFirstHitRateBaseVOne}{0.073}

\newcommand{\nNoCandBaseVOne}{0.134}

\newcommand{\nPHitBaseVOne}{0.172}

\newcommand{\nCorrFinBaseVOne}{0.20}

\newcommand{\nCandsMainFourHundredVOne}{12.3}

\newcommand{\nFirstHitRateMainFourHundredVOne}{0.076}

\newcommand{\nNoCandMainFourHundredVOne}{0.001}

\newcommand{\nPHitMainFourHundredVOne}{0.432}

\newcommand{\nCorrFinMainFourHundredVOne}{0.96}

\newcommand{\nCandsMainSOneFourHundredVOne}{6.4}

\newcommand{\nFirstHitRateMainSOneFourHundredVOne}{0.095}

\newcommand{\nNoCandMainSOneFourHundredVOne}{0.001}

\newcommand{\nPHitMainSOneFourHundredVOne}{0.386}

\newcommand{\nCorrFinMainSOneFourHundredVOne}{0.96}

\newcommand{\nCandsDirectFourHundredVOne}{1.0}

\newcommand{\nFirstHitRateDirectFourHundredVOne}{0.119}

\newcommand{\nNoCandDirectFourHundredVOne}{0.011}

\newcommand{\nPHitDirectFourHundredVOne}{0.118}

\newcommand{\nCorrFinDirectFourHundredVOne}{0.12}

\newcommand{\nUnionBase}{83.7}

\newcommand{\nFirstEntropyBase}{2.51}

\newcommand{\nUnionBaseTOne}{167.9}

\newcommand{\nFirstEntropyBaseTOne}{3.33}

\newcommand{\nUnionMainFifty}{73.8}

\newcommand{\nFirstEntropyMainFifty}{1.85}

\newcommand{\nUnionMainTwoHundred}{113.3}

\newcommand{\nFirstEntropyMainTwoHundred}{1.22}

\newcommand{\nUnionMainFourHundred}{118.0}

\newcommand{\nFirstEntropyMainFourHundred}{0.86}

\newcommand{\nUnionMainSOneFourHundred}{73.2}

\newcommand{\nFirstEntropyMainSOneFourHundred}{1.02}

\newcommand{\nUnionLongSTwoThirtyTwoHundred}{61.5}

\newcommand{\nFirstEntropyLongSTwoThirtyTwoHundred}{0.62}

\newcommand{\nUnionLongSThreeThirtyTwoHundred}{56.4}

\newcommand{\nFirstEntropyLongSThreeThirtyTwoHundred}{0.32}

\newcommand{\nUnionLongSFourThirtyTwoHundred}{81.2}

\newcommand{\nFirstEntropyLongSFourThirtyTwoHundred}{0.36}

\newcommand{\nUnionBetaZeroPtZeroFourFourHundred}{79.1}

\newcommand{\nFirstEntropyBetaZeroPtZeroFourFourHundred}{1.71}

\newcommand{\nUnionDapoFourHundred}{70.0}

\newcommand{\nFirstEntropyDapoFourHundred}{1.22}

\newcommand{\nUnionLenOneTwentyEightLOneKFourHundred}{20.0}

\newcommand{\nFirstEntropyLenOneTwentyEightLOneKFourHundred}{0.17}

\newcommand{\nUnionLenTwoKLOneKFourHundred}{97.4}

\newcommand{\nFirstEntropyLenTwoKLOneKFourHundred}{1.23}

\newcommand{\nUnionBasePersist}{96.5}

\newcommand{\nFirstEntropyBasePersist}{2.59}

\newcommand{\nUnionBaseShot}{40.7}

\newcommand{\nFirstEntropyBaseShot}{2.10}

\newcommand{\nUnionDirectBase}{17.3}

\newcommand{\nFirstEntropyDirectBase}{2.04}

\newcommand{\nUnionDirectFourHundred}{1.2}

\newcommand{\nFirstEntropyDirectFourHundred}{0.10}

\newcommand{\nKOneBaseLOneTwentyEightFour}{0.015}

\newcommand{\nKTruncLenOneTwentyEightFourHundredFour}{75\%}

\newcommand{\nKTokensLenOneTwentyEightSOneFourHundredFour}{21}

\newcommand{\nKOneMainLTwoKFourHundredFour}{0.487}

\newcommand{\nKOneTwentyEightMainLTwoKFourHundredFour}{0.839}

\newcommand{\nKOneTwentyEightBaseLTwoKFour}{0.587}

\newcommand{\nKOneBaseTZeroPtThreeFour}{0.168}

\newcommand{\nKOneBaseTZeroPtThreeFourStr}{0.079}

\newcommand{\nKTruncBaseTZeroPtThreeFour}{22\%}

\newcommand{\nKOneBaseGreedyFour}{0.174}

\newcommand{\nKOneBaseGreedyFourStr}{0.044}

\newcommand{\nKTruncBaseGreedyFour}{34\%}

\newcommand{\nKOneMainFourHundredFour}{0.422}

\newcommand{\nKOneTwentyEightMainFourHundredFour}{0.768}

\newcommand{\nKTruncQSeventeenDirectBaseFour}{100\%}

\newcommand{\nKOneQSeventeenDirectFourHundredFour}{0.267}

\newcommand{\nKOneTwentyEightQSeventeenDirectFourHundredFour}{0.278}

\newcommand{\nDispRatioBaseNTwentyFortyEightFour}{1.06}

\newcommand{\nDispPBaseNTwentyFortyEightFour}{0.013}

\newcommand{\nDispRatioBaseNTwentyFortyEightFourStr}{1.03}

\newcommand{\nDispPBaseNTwentyFortyEightFourStr}{0.104}

\newcommand{\nDispRatioMainFourHundredNTwentyFortyEightFour}{1.02}

\newcommand{\nDispPMainFourHundredNTwentyFortyEightFour}{0.253}

\newcommand{\nDispRatioMainFourHundredNTwentyFortyEightFourStr}{1.02}

\newcommand{\nDispPMainFourHundredNTwentyFortyEightFourStr}{0.253}

\newcommand{\nDispRatioDirectBaseNTwentyFortyEightFour}{1.01}

\newcommand{\nDispPDirectBaseNTwentyFortyEightFour}{0.378}

\newcommand{\nDispRatioDirectBaseNTwentyFortyEightFourStr}{1.01}

\newcommand{\nDispPDirectBaseNTwentyFortyEightFourStr}{0.400}

\newcommand{\nDispRatioDirectFourHundredNTwentyFortyEightFour}{4.84}

\newcommand{\nDispPDirectFourHundredNTwentyFortyEightFour}{\ensuremath{<}0.001}

\newcommand{\nDispRatioDirectFourHundredNTwentyFortyEightFourStr}{4.84}

\newcommand{\nDispPDirectFourHundredNTwentyFortyEightFourStr}{\ensuremath{<}0.001}

\newcommand{\nDispRatioBaseTOneNTwentyFortyEightFour}{1.02}

\newcommand{\nDispPBaseTOneNTwentyFortyEightFour}{0.167}

\newcommand{\nDispRatioBaseTOneNTwentyFortyEightFourStr}{1.01}

\newcommand{\nDispPBaseTOneNTwentyFortyEightFourStr}{0.403}

\newcommand{\nDispRatioMainSOneFourHundredNTwentyFortyEightFour}{0.98}

\newcommand{\nDispPMainSOneFourHundredNTwentyFortyEightFour}{0.760}

\newcommand{\nDispRatioMainSOneFourHundredNTwentyFortyEightFourStr}{0.98}

\newcommand{\nDispPMainSOneFourHundredNTwentyFortyEightFourStr}{0.760}

\newcommand{\nDispRatioDirectSOneFourHundredNTwentyFortyEightFour}{4.05}

\newcommand{\nDispPDirectSOneFourHundredNTwentyFortyEightFour}{\ensuremath{<}0.001}

\newcommand{\nDispRatioDirectSOneFourHundredNTwentyFortyEightFourStr}{4.05}

\newcommand{\nDispPDirectSOneFourHundredNTwentyFortyEightFourStr}{\ensuremath{<}0.001}

\newcommand{\nDroppedReasonBinZeroFour}{0.59}

\newcommand{\nDroppedReasonBinLowFour}{0.10}

\newcommand{\nDroppedReasonBinMidFour}{0.01}

\newcommand{\nDroppedReasonBinHighFour}{0.00}

\newcommand{\nDroppedReasonBinTopFour}{0.00}

\newcommand{\nDroppedDirectBinZeroFour}{1.00}

\newcommand{\nDroppedDirectBinLowFour}{0.91}

\newcommand{\nDroppedDirectBinMidFour}{0.63}

\newcommand{\nDroppedDirectBinHighFour}{0.44}

\newcommand{\nDroppedTZeroSixReasonBinZeroFour}{0.38}

\newcommand{\nDroppedTZeroSixReasonBinLowFour}{0.05}

\newcommand{\nDroppedTZeroSixReasonBinMidFour}{0.00}

\newcommand{\nDroppedTZeroSixReasonBinHighFour}{0.00}

\newcommand{\nDroppedTZeroSixReasonBinTopFour}{0.00}

\newcommand{\nDroppedTZeroSixDirectBinZeroFour}{0.97}

\newcommand{\nDroppedTZeroSixDirectBinLowFour}{0.78}

\newcommand{\nDroppedTZeroSixDirectBinMidFour}{0.64}

\newcommand{\nDroppedTZeroSixDirectBinHighFour}{0.44}

\newcommand{\nFrPassOneBaseNFour}{0.089}

\newcommand{\nFrPassOneTwentyEightBaseNFour}{0.565}

\newcommand{\nFrPassOneMainNFour}{0.438}

\newcommand{\nFrPassOneTwentyEightMainNFour}{0.765}

\newcommand{\nFrAheadToMainNFour}{512}

\newcommand{\nFrBehindFromMainNFour}{none}

\newcommand{\nFrTruncMainNFour}{55\%}

\newcommand{\nFrPassOneDirBaseNFour}{0.018}

\newcommand{\nFrPassOneTwentyEightDirBaseNFour}{0.243}

\newcommand{\nFrPassOneDirNFour}{0.120}

\newcommand{\nFrPassOneTwentyEightDirNFour}{0.130}

\newcommand{\nFrAheadToDirNFour}{9}

\newcommand{\nFrBehindFromDirNFour}{34}

\newcommand{\nFrPassOneBaseSmallFour}{0.088}

\newcommand{\nFrPassOneTwentyEightBaseSmallFour}{0.569}

\newcommand{\nFrPassOneMainSOneFour}{0.385}

\newcommand{\nFrPassOneTwentyEightMainSOneFour}{0.729}

\newcommand{\nFrAheadToMainSOneFour}{128}

\newcommand{\nFrBehindFromMainSOneFour}{none}

\newcommand{\nFrPassOneBaseTOneFour}{0.076}

\newcommand{\nFrPassOneTwentyEightBaseTOneFour}{0.619}

\newcommand{\nFrPassOneMainTOneFour}{0.421}

\newcommand{\nFrPassOneTwentyEightMainTOneFour}{0.842}

\newcommand{\nFrAheadToMainTOneFour}{128}

\newcommand{\nFrBehindFromMainTOneFour}{none}

\newcommand{\nTAboveLuckMainFourHundredReasonSingle}{\ensuremath{+}0.302}
\newcommand{\nTAboveLuckMainFourHundredReasonSingleCI}{[\ensuremath{+}0.262, \ensuremath{+}0.342]}

\newcommand{\nTAboveLuckMainSOneFourHundredReasonSingle}{\ensuremath{+}0.220}
\newcommand{\nTAboveLuckMainSOneFourHundredReasonSingleCI}{[\ensuremath{+}0.180, \ensuremath{+}0.258]}

\newcommand{\nTDiffOneMainLTwoKFourHundredCapTwoK}{\ensuremath{+}0.320}

\newcommand{\nTDiffOneTwentyEightMainLTwoKFourHundredCapTwoK}{\ensuremath{+}0.252}

\newcommand{\nTAheadToMainLTwoKFourHundredCapTwoK}{128}

\newcommand{\nTBehindFromMainLTwoKFourHundredCapTwoK}{none}

\newcommand{\nTDiffOneLenTwoKFourHundredCapTwoK}{\ensuremath{+}0.256}

\newcommand{\nTDiffOneTwentyEightLenTwoKFourHundredCapTwoK}{\ensuremath{+}0.191}

\newcommand{\nTAheadToLenTwoKFourHundredCapTwoK}{128}

\newcommand{\nTBehindFromLenTwoKFourHundredCapTwoK}{none}

\newcommand{\nTDiffOneLenTwoKSOneFourHundredCapTwoK}{\ensuremath{+}0.275}

\newcommand{\nTDiffOneTwentyEightLenTwoKSOneFourHundredCapTwoK}{\ensuremath{+}0.211}

\newcommand{\nTAheadToLenTwoKSOneFourHundredCapTwoK}{128}

\newcommand{\nTBehindFromLenTwoKSOneFourHundredCapTwoK}{none}

\newcommand{\nTDiffOneLenOneTwentyEightFourHundredCapOneTwentyEight}{\ensuremath{+}0.236}

\newcommand{\nTDiffOneTwentyEightLenOneTwentyEightFourHundredCapOneTwentyEight}{\ensuremath{-}0.033}

\newcommand{\nTAheadToLenOneTwentyEightFourHundredCapOneTwentyEight}{55}

\newcommand{\nTBehindFromLenOneTwentyEightFourHundredCapOneTwentyEight}{113}

\newcommand{\nTDiffOneLenOneTwentyEightSOneFourHundredCapOneTwentyEight}{\ensuremath{+}0.138}

\newcommand{\nTDiffOneTwentyEightLenOneTwentyEightSOneFourHundredCapOneTwentyEight}{\ensuremath{-}0.184}

\newcommand{\nTAheadToLenOneTwentyEightSOneFourHundredCapOneTwentyEight}{12}

\newcommand{\nTBehindFromLenOneTwentyEightSOneFourHundredCapOneTwentyEight}{23}

\newcommand{\nTDiffOneLenOneTwentyEightTOneFourHundredCapOneTwentyEightTone}{\ensuremath{+}0.239}

\newcommand{\nTDiffOneTwentyEightLenOneTwentyEightTOneFourHundredCapOneTwentyEightTone}{\ensuremath{-}0.021}

\newcommand{\nTAheadToLenOneTwentyEightTOneFourHundredCapOneTwentyEightTone}{73}

\newcommand{\nTBehindFromLenOneTwentyEightTOneFourHundredCapOneTwentyEightTone}{none}

\newcommand{\nTDiffOneLenOneTwentyEightSOneTOneFourHundredCapOneTwentyEightTone}{\ensuremath{+}0.141}

\newcommand{\nTDiffOneTwentyEightLenOneTwentyEightSOneTOneFourHundredCapOneTwentyEightTone}{\ensuremath{-}0.199}

\newcommand{\nTAheadToLenOneTwentyEightSOneTOneFourHundredCapOneTwentyEightTone}{16}

\newcommand{\nTBehindFromLenOneTwentyEightSOneTOneFourHundredCapOneTwentyEightTone}{29}

\newcommand{\nTDiffOneBasePersistBaseControls}{\ensuremath{+}0.009}

\newcommand{\nTDiffOneTwentyEightBasePersistBaseControls}{\ensuremath{+}0.022}

\newcommand{\nTAheadToBasePersistBaseControls}{102}

\newcommand{\nTBehindFromBasePersistBaseControls}{none}

\newcommand{\nTDiffOneBaseShotBaseControls}{\ensuremath{-}0.094}

\newcommand{\nTDiffOneTwentyEightBaseShotBaseControls}{\ensuremath{-}0.107}

\newcommand{\nTAheadToBaseShotBaseControls}{0}

\newcommand{\nTBehindFromBaseShotBaseControls}{1}

\newcommand{\nTDiffOneMainFourHundredVsBaseTzeroThree}{\ensuremath{+}0.254}

\newcommand{\nTDiffOneTwentyEightMainFourHundredVsBaseTzeroThree}{\ensuremath{+}0.248}

\newcommand{\nTAheadToMainFourHundredVsBaseTzeroThree}{128}

\newcommand{\nTBehindFromMainFourHundredVsBaseTzeroThree}{none}

\newcommand{\nTDiffOneMainFourHundredVsBaseGreedy}{\ensuremath{+}0.248}

\newcommand{\nTDiffOneBaseTOnePtTwoBaseHot}{\ensuremath{-}0.042}

\newcommand{\nTDiffOneTwentyEightBaseTOnePtTwoBaseHot}{\ensuremath{-}0.025}

\newcommand{\nTAheadToBaseTOnePtTwoBaseHot}{0}

\newcommand{\nTBehindFromBaseTOnePtTwoBaseHot}{none}

\newcommand{\nTDiffOneBaseTOnePtFourBaseHot}{\ensuremath{-}0.105}

\newcommand{\nTDiffOneTwentyEightBaseTOnePtFourBaseHot}{\ensuremath{-}0.216}

\newcommand{\nTAheadToBaseTOnePtFourBaseHot}{0}

\newcommand{\nTBehindFromBaseTOnePtFourBaseHot}{1}

\newcommand{\nTAboveLuckDirectFourHundredDirectSingle}{\ensuremath{-}0.004}
\newcommand{\nTAboveLuckDirectFourHundredDirectSingleCI}{[\ensuremath{-}0.038, \ensuremath{+}0.030]}

\newcommand{\nTAboveLuckDirectSOneFourHundredDirectSingle}{\ensuremath{+}0.006}
\newcommand{\nTAboveLuckDirectSOneFourHundredDirectSingleCI}{[\ensuremath{-}0.030, \ensuremath{+}0.042]}

\newcommand{\nTDiffOneDirectBetaZeroPtZeroFourFourHundredDirectSingle}{\ensuremath{+}0.094}

\newcommand{\nTDiffOneTwentyEightDirectBetaZeroPtZeroFourFourHundredDirectSingle}{\ensuremath{-}0.112}

\newcommand{\nTAheadToDirectBetaZeroPtZeroFourFourHundredDirectSingle}{9}

\newcommand{\nTBehindFromDirectBetaZeroPtZeroFourFourHundredDirectSingle}{33}

\newcommand{\nTDiffOneDirectBetaZeroPtSixteenFourHundredDirectSingle}{\ensuremath{+}0.025}

\newcommand{\nTDiffOneTwentyEightDirectBetaZeroPtSixteenFourHundredDirectSingle}{\ensuremath{-}0.006}

\newcommand{\nTAheadToDirectBetaZeroPtSixteenFourHundredDirectSingle}{26}

\newcommand{\nTBehindFromDirectBetaZeroPtSixteenFourHundredDirectSingle}{none}

\newcommand{\nTDiffOneDirectGFourFourHundredDirectSingle}{\ensuremath{+}0.120}

\newcommand{\nTDiffOneTwentyEightDirectGFourFourHundredDirectSingle}{\ensuremath{-}0.137}

\newcommand{\nTAheadToDirectGFourFourHundredDirectSingle}{7}

\newcommand{\nTBehindFromDirectGFourFourHundredDirectSingle}{24}

\newcommand{\nTDiffOneDirectGThirtyTwoRTenTwentyFourFourHundredDirectSingle}{\ensuremath{+}0.094}

\newcommand{\nTDiffOneTwentyEightDirectGThirtyTwoRTenTwentyFourFourHundredDirectSingle}{\ensuremath{-}0.165}

\newcommand{\nTAheadToDirectGThirtyTwoRTenTwentyFourFourHundredDirectSingle}{5}

\newcommand{\nTBehindFromDirectGThirtyTwoRTenTwentyFourFourHundredDirectSingle}{15}

\newcommand{\nTDiffOneQSeventeenMainFourHundredQReason}{\ensuremath{+}0.157}

\newcommand{\nTDiffOneTwentyEightQSeventeenMainFourHundredQReason}{\ensuremath{+}0.053}

\newcommand{\nTAheadToQSeventeenMainFourHundredQReason}{128}

\newcommand{\nTBehindFromQSeventeenMainFourHundredQReason}{none}

\newcommand{\nTDiffOneQSeventeenDirectFourHundredQDirect}{\ensuremath{+}0.267}

\newcommand{\nTDiffOneTwentyEightQSeventeenDirectFourHundredQDirect}{\ensuremath{+}0.273}

\newcommand{\nTAheadToQSeventeenDirectFourHundredQDirect}{128}

\newcommand{\nTBehindFromQSeventeenDirectFourHundredQDirect}{none}

\newcommand{\nTrendOneTwentyEightLenOneTwentyEightFourHundred}{\ensuremath{-}0.023}

\newcommand{\nTrendTwoFiftySixLenTwoFiftySixLOneKFourHundredCutTwoFiftySix}{\ensuremath{-}0.014}

\newcommand{\nTrendTwoFiftySixLenTwoFiftySixSOneLOneKFourHundredCutTwoFiftySix}{\ensuremath{-}0.002}

\newcommand{\nTrendFiveTwelveLenFiveTwelveLOneKFourHundredCutFiveTwelve}{\ensuremath{+}0.165}

\newcommand{\nTrendFiveTwelveLenFiveTwelveSOneLOneKFourHundredCutFiveTwelve}{\ensuremath{+}0.081}

\newcommand{\nTrendTenTwentyFourMainFourHundred}{\ensuremath{+}0.213}

\newcommand{\nTrendTwentyFortyEightLenTwoKFourHundred}{\ensuremath{+}0.226}

\newcommand{\nTrendSpearman}{0.96}

\newcommand{\nTrendP}{\ensuremath{<}0.001}

\newcommand{\nTokPerCandBase}{152}

\newcommand{\nTokPerCandBaseTOne}{124}

\newcommand{\nTokPerCandMainFifty}{141}

\newcommand{\nTokPerCandMainTwoHundred}{80}

\newcommand{\nTokPerCandMainFourHundred}{58}

\newcommand{\nTokPerCandMainSOneFourHundred}{91}

\newcommand{\nTokPerCandLongSTwoThirtyTwoHundred}{56}

\newcommand{\nTokPerCandLongSThreeThirtyTwoHundred}{68}

\newcommand{\nTokPerCandLongSFourThirtyTwoHundred}{57}

\newcommand{\nTokPerCandBetaZeroPtZeroFourFourHundred}{135}

\newcommand{\nTokPerCandDapoFourHundred}{98}

\newcommand{\nTokPerCandLenOneTwentyEightLOneKFourHundred}{89}

\newcommand{\nTokPerCandLenTwoKLOneKFourHundred}{92}

\newcommand{\nTokPerCandBasePersist}{155}

\newcommand{\nTokPerCandBaseShot}{113}

\newcommand{\nTokPerCandDirectBase}{31}

\newcommand{\nTokPerCandDirectFourHundred}{21}

\newcommand{\nLiftPriorSingleMainAsdirectFourHundred}{8.83}

\newcommand{\nLiftOwnSingleMainAsdirectLOneKFourHundred}{6.00}
\newcommand{\nLiftOwnSingleMainAsdirectLOneKFourHundredCI}{[5.42, 6.65]}

\newcommand{\nLiftOwnSingleDirectBase}{1.08}

\newcommand{\nLiftPriorSingleDirectBase}{2.25}

\newcommand{\nAnnPrecBase}{0.994}

\newcommand{\nAnnRecBase}{1.000}

\newcommand{\nAnnRefCandsBase}{169}

\newcommand{\nAnnPrecBaseVOne}{1.000}

\newcommand{\nAnnRecBaseVOne}{1.000}

\newcommand{\nAnnRefCandsBaseVOne}{151}

\newcommand{\nAnnTracesBase}{60}

\newcommand{\nAnnPrecMain}{1.000}

\newcommand{\nAnnRecMain}{1.000}

\newcommand{\nAnnRefCandsMain}{532}

\newcommand{\nAnnPrecMainVOne}{1.000}

\newcommand{\nAnnRecMainVOne}{1.000}

\newcommand{\nAnnRefCandsMainVOne}{531}

\newcommand{\nAnnTracesMain}{60}

\newcommand{\nAnnKappaAnyHit}{1.00}

\newcommand{\nAnnKappaFalseSucc}{0.62}

\newcommand{\nAnnKappaMTwo}{0.94}

\newcommand{\nAnnCandFOne}{0.991}

\newcommand{\nAnnFalseSuccRef}{16}

\newcommand{\nAnnFalseSuccExt}{5}

\newcommand{\nAnnKappaFalseSuccExt}{0.44}

\newcommand{\nTpProblems}{18}

\newcommand{\nTpCompletions}{36}

\newcommand{\nTpMainCorrect}{23}

\newcommand{\nTpMainTrunc}{13}

\newcommand{\nTpMainTruncHit}{1}

\newcommand{\nTpMainCandsMed}{12}

\newcommand{\nTpMainCandsMax}{21}

\newcommand{\nTpBaseCandsMed}{3}

\newcommand{\nTpBaseCandsMax}{7}

\newcommand{\nTpBaseCorrect}{3}

\newcommand{\nTpBaseWrong}{24}

\newcommand{\nTpBaseNoAns}{9}

\newcommand{\nTpBaseStopped}{7}

\newcommand{\nTpOnlyBaseProblems}{2}

\newcommand{\nTpOnlyBaseMainTrunc}{4}

\newcommand{\nTpOnlyBaseCandsMin}{15}

\newcommand{\nTpOnlyBaseCandsMax}{21}

\setdecision{rule5}{a}
\setdecision{rule6}{unresolved}
\setdecision{rule7}{change}
\setdecision{rule9margin}{rise}
\setdecision{rule9target}{reads}
\setdecision{rule9targetdirect}{reads}
\setdecision{cOneTemp}{both}
\setdecision{lossDapo}{same}
\setdecision{directCross}{all}
\setdecision{ruleTen}{t1}
\setdecision{cSixReach}{sampleeff}

\newcommand{\cTrainT}{1.0}        %
\newcommand{\cEvalT}{0.6}         %
\newcommand{\cEvalTopP}{0.95}     %
\newcommand{\cTOne}{1.0}          %
\newcommand{\cEps}{0.2}           %
\newcommand{\cBetaSmall}{0.01}    %
\newcommand{\cBetaLarge}{0.04}    %
\newcommand{\QwenSmall}{Qwen3-0.6B}  %
\newcommand{\QwenLarge}{Qwen3-1.7B}
\newcommand{\cGpuHours}{720}  %
\newcommand{\cBetaHuge}{0.16}    %
\newcommand{\cTHotA}{1.2}\newcommand{\cTHotB}{1.4}   %

\makeatletter

\renewcommand{\@noticestring}{Preprint.}

\makeatother

\title{One Model, Two Verdicts: When GRPO Sharpens and When It Expands, Measured Against Exact Luck Baselines}

\author{%
  Zhenhao Zhang \\
  Columbia University \\
  \texttt{zz3530@columbia.edu} \\
  \And
  Hancen Fan \\
  Columbia University \\
  \texttt{hf2553@columbia.edu} \\
  \And
  Xinyi Yang \\
  Columbia University \\
  \texttt{xy2769@columbia.edu} \\
}

\begin{document}
\maketitle

\begin{abstract}
Reinforcement learning with verifiable rewards raises a model's pass@1; whether it also raises pass@k at large $k$,
and so expands what the model can solve, is disputed. We test this question where the alternatives can be made
exact. On Countdown, with one model (\QwenSmall{}), one split, one GRPO recipe and two output formats, we compute
exact target-blind chance curves, pair every trained model against the identically decoded base with simultaneous
bands over $k$ at $n = 2048$ samples per problem, and treat training seeds as replicates. Two verdicts result. With
answer-only outputs, GRPO collapses onto one answer per problem: pass@1 rises from \nPassOneDirBaseFour{} to
\nPassOneDirFour{} and the base is certified ahead from $k = \nBehindFromDirFour{}$ on, in every seed and
checkpoint. With a reasoning prompt, the same recipe lifts the whole curve (pass@1 from \nPassOneBaseFour{} to
\nPassOneMainFour{}; pass@1024 from \nPassTenTwentyFourBaseFour{} to \nPassTenTwentyFourMainFour{}), certified ahead
at every $k$ up to \nAheadToMainFour{} against the base at either decoding temperature. In both formats, what changes
is how a sample is spent: the reasoning policy tries more candidates and answers only after a verified hit; the
answer-only policy keeps one better-informed guess. A sampler that never reads the target overtakes both models
from $k = 512$ at the default decoding, so a large-$k$ gain counts as capability only against such a curve. Each
verdict is bounded by the base's decoding, the token budget and training time.

\end{abstract}

\section{Introduction}
\label{sec:intro}

\begin{figure}[t]
  \centering
  \includegraphics[width=\figwidth]{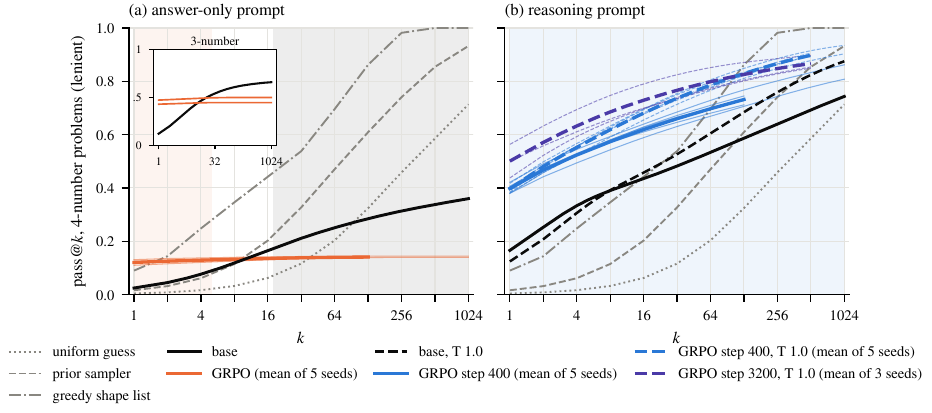}
  \caption{pass@k on 4-number Countdown problems (lenient score), $k$ up to $n/2$ of the pooled evaluations
  ($n = 2048$ for the base and the step-400 checkpoints; seed means with thin per-seed lines; dashed: decoded at
  temperature \cTOne{}). Grey: three samplers that never read the target. (a) Answer-only prompt: GRPO collapses onto
  one answer per problem and the base overtakes it at small $k$. (b) Reasoning prompt: the same recipe is ahead at
  every $k$. Shading marks the $k$ ranges where the simultaneous band certifies one side ahead.}
  \label{fig:passk}
\end{figure}

Does reinforcement learning with verifiable rewards (RLVR) teach a language model anything it could not already do?
One camp reads pass@k, the chance that one of $k$ samples is correct, and finds the base model ahead once $k$ is
large: RLVR \emph{sharpens} a distribution whose support it rarely widens \citep{yue2025limit,wu2025leash}. The
other finds trained models ahead at every $k$ on many tasks and concludes that training \emph{expands} the reasoning boundary
\citep{liu2025prorl}. Both camps compare the same statistic and face the same two objections. First, success at
large $k$ is within reach of guessing, since on a task with a small answer space, a sampler that never reads the
problem solves most instances in a few hundred draws. Second, a ``sample'' is not a fixed unit of work, since in
one format it is a guess and in another a whole search with its own verification.

We measure the dispute where both objections can be answered exactly. Countdown asks for an arithmetic expression
over a few given numbers that equals a target. Its answer space is small enough that the success of target-blind
guessing can be computed for every problem and every $k$, its verifier is exact, and the same model can be trained
to answer in one line or reason first. We take one model (\QwenSmall{}), one evaluation split, one GRPO recipe
and two output formats. For both formats, we ask: over what range of $k$ is the trained model ahead of the
identically decoded base, and what does the answer depend on?

The two formats give opposite verdicts (Figure~\ref{fig:passk}). With answer-only outputs, GRPO collapses onto one
answer per problem; pass@1 rises from \nPassOneDirBaseFour{} to \nPassOneDirFour{} on 4-number problems and the
base is certified ahead from $k = \nBehindFromDirFour{}$ on, in every seed and checkpoint: the sharpening camp's
result, reproduced at sub-billion scale with a certified crossover. With a reasoning prompt, the same recipe raises
pass@1 to \nPassOneMainFour{} and pass@1024 from \nPassTenTwentyFourBaseFour{} to \nPassTenTwentyFourMainFour{}, and is
certified ahead at every $k$ up to \nAheadToMainFour{}, against the base at its default decoding and at the
temperature that maximises the base's own coverage. What the formats share is a mechanism, not a verdict: GRPO
changes how a sample is spent. The reasoning policy tries more candidate expressions per sample and answers only
after a verified hit, so its remaining failures are almost all truncations at the token cap; the answer-only
policy, which cannot search inside a sample, keeps a single answer that is better informed than the base's guess
but no longer diverse.

Our contributions: exact target-blind chance curves for pass@k and a protocol that pairs every claim against the
identically decoded base, with simultaneous bands over $k$ and training seeds as replicates (Section~\ref{sec:setup});
the two-format contrast under one recipe, certified in every seed, with a matched-$n$ account of new reach
(Section~\ref{sec:results}); a candidate-level account of the reasoning gain (Section~\ref{sec:mechanism}); and the bounds
of both verdicts across budget, training time, loss, KL, group size, decoding and model size
(Sections~\ref{sec:budget}--\ref{sec:robustness}).

\section{Related work}
\label{sec:related}
\paragraph{Sharpening or expanding.}
\citet{yue2025limit} find the base ahead of RLVR models at large $k$ and read RLVR as sharpening. \citet{wu2025leash}
measure per-problem support at $n$ up to $16{,}384$ and find shrinkage exceeding expansion, while noting that a
success of rate $s$ is seen with probability $1-(1-s)^n$. \citet{liu2025prorl} report the opposite under prolonged
training and tie it to the base's starting coverage. \citet{yuan2025compose} find gains on compositions of skills the base
already has, and \citet{zhang2025interplay} at the edge of competence. \citet{zhou2026inversion}, \citet{nguyen2025paradox}, \citet{he2025unlikely} and
\citet{matsutani2025squeezes} describe the collapse of per-problem diversity behind a crossover.
\citet{qin2025decomposing} split problem solving into planning, execution and verification and find a ``coverage
wall''. \citet{bangera2026pencil} and \citet{rath2026passk} report both-rise outcomes and what pass@k misses. We add
not a third verdict but a design in which one recipe gives both, so the difference can be attributed to format, budget
and decoding rather than to task or model.
\paragraph{pass@k as a statistic.}
We use the unbiased estimator of \citet{chen2021codex} at $k \le n/2$ and the paired bootstrap with simultaneous
bands and certified crossovers of \citet{yang2026crossover}, who also show that asymmetric truncation can create or
mask a crossover. \citet{dragoi2025beyond} argue for breadth and depth beyond pass@k and \citet{hariri2025dontpass}
for credible intervals. \citet{kazdan2025passk} and \citet{schaeffer2025monkeys} model the heavy-tailed per-problem
success rates behind pass@k scaling and forecast it beyond the sampled budget. \citet{brown2024monkeys} document log-linear coverage growth.
Hypothesis-only baselines \citep{poliak2018hypothesis} are the NLP precedent for our target-blind curves. No prior
work on this question computes such a curve.
\paragraph{Countdown, search and sampling.}
Countdown is a standard testbed for RL on small models \citep{pan2025tinyzero,gandhi2024sos,gandhi2025habits,
park2025countdown,khalifa2026countdowncode}. Closest is \citet{qin2025backtrack}: with models trained from scratch,
best-of-$n$ sampling beats in-trace search at equal compute, and after GRPO a direct-answer model loses diversity
while a backtracking one does not. We add a pretrained model, exact chance curves, matched-$n$ coverage and the
candidate-level account. \citet{gai2025smoothing} see a crossover on Countdown only at $K$ in the thousands, which
bounds how far a lead measured to $k = 1024$ can be read. \citet{qiu2025es} report low accuracy for a sub-1B model under every fine-tuning
method they compare; with a reasoning prompt and a different model and split, our runs do better.
\paragraph{Diversity, KL, length.}
Reverse KL is mode-seeking \citep{li2025divergence}, though \citet{gxchen2025kl} argue that in KL-regularized RL the
collapse depends on the regularization strength and reward scale rather than on the direction of the KL. DAPO \citep{yu2025dapo} drops the KL term and the
length bias of the per-response loss, under which wrong answers lengthen \citep{liu2025drgrpo,fatemi2025concise}. Proposed remedies include larger rollout groups \citep{hu2025brorl}, entropy
control \citep{cui2025entropy}, exploration bonuses \citep{song2025outcome}, and objectives that reward pass@k or
diversity among correct answers \citep{walder2025pkpo,chen2025passktraining,lochab2026ucpo}.
\citet{wu2025position} argue for budget-matched comparisons, \citet{snell2024scaling} compare test-time and
parameter scaling at matched FLOPs, and \citet{chen2025rethinking} match fine-tuning to the test-time pass@$N$ strategy. We test KL, group size,
loss and cap as controls.

\section{Setup and measurement}
\label{sec:setup}
\begin{figure}[t]
  \centering
  \fbox{\begin{minipage}{0.97\linewidth}\footnotesize
  \textbf{Input} (reasoning prompt): \textit{Using the numbers [2, 46, 82, 23], write an arithmetic expression that
  equals 36. Use each number exactly once, with only +, -, *, / and parentheses. First reason step by step: try
  candidate expressions and check their values. Then give only the final expression inside
  \texttt{<answer> </answer>} tags, for example \texttt{<answer>(1 + 2) / 3</answer>}.} The answer-only prompt
  asks the model to \textit{think briefly} instead.\\[3pt]
  \textbf{Output} (GRPO, step 400; abridged from Appendix~\ref{app:trace}):\\
  \texttt{Let's try (2 + 46) + (82 - 23) = 48 + 59 = 107. Too big.}\\
  \texttt{[... five more candidates ...]}\\
  \texttt{How about (82 - 23) - (46 /2) = 59 -23 = 36. Yes! That works.}\\
  \texttt{So the expression would be <answer>(82 - 23 - (46 / 2))</answer>}\\[3pt]
  \textbf{Scoring.} The answer uses each number once and equals 36, so it is correct. The base sample in Appendix~\ref{app:trace} answers \texttt{(82 - 46)}: its value is 36, but it leaves out 2 and 23, so both
  verifiers reject it.
  \end{minipage}}
  \caption{A 4-number Countdown problem from the evaluation split, with a trained model's answer. Each expression
  a sample writes down and evaluates is a \emph{candidate}; pass@$k$ is the probability that at least one of $k$
  samples is correct.}
  \label{fig:example}
\end{figure}
\paragraph{Task, model, training.}
A Countdown problem gives three or four numbers and a target; a solution is an expression over $+,-,\times,\div$
that uses every number once and equals the target. Figure~\ref{fig:example} shows a problem, the prompt and a trained model's answer. We hold out a fixed evaluation split of \nProblemsAll{} problems
(\nProblemsThree{} with three numbers, \nProblemsFour{} with four), deduplicated against the training problems; the
4-number stratum is the headline, since at large $k$ almost any sampler solves the 3-number problems (Appendix~\ref{app:reach}). The \emph{strict} verifier accepts a final expression that uses exactly the given numbers
and equals the target; the \emph{lenient} one repairs the format and applies the same test (lenient first, strict in
parentheses). The policy is \QwenSmall{} \citep{yang2025qwen3} in non-thinking mode, trained with GRPO
\citep{shao2024deepseekmath} in TRL \citep{vonwerra2020trl} with vLLM rollouts \citep{kwon2023vllm}: per-response
loss, learning rate $10^{-6}$, $G = 8$ completions per prompt, 256 rollouts per step at temperature \cTrainT{}, clip
$\epsilon = \cEps$ \citep{schulman2017ppo}, no KL term unless stated, 400 steps, binary reward from the strict
verifier. The \emph{reasoning} prompt asks for work towards the target and a final answer in a tag (1024-token cap);
the \emph{answer-only} prompt asks for the expression alone (64-token cap). Ablations change one thing: KL
($\beta = \cBetaSmall$, $\cBetaLarge$), group size ($G = 4$, $16$ at the same rollouts per step), loss (DAPO
\citep{yu2025dapo}), training cap (128 to 2048 tokens), training time (3200 steps), seed, and model (\QwenLarge{}).
\paragraph{Evaluation and chance curves.}
Each evaluation draws $n = 256$ samples per problem at temperature \cEvalT{}, top-$p$ \cEvalTopP{}, no top-$k$; eight
evaluation seeds of the base and the step-400 checkpoints are pooled to $n = 2048$. The base is also decoded at
temperature \cTOne{} with top-$p$ off, the stronger large-$k$ setting among those tested, and the trained models likewise for
the matched comparison. We use the unbiased pass@k estimator \citep{chen2021codex}, reporting pass@k up to
$k = n/2$. Three target-blind samplers are computed exactly for every problem: a \emph{uniform guess} over valid
expressions; the \emph{prior sampler}, which draws an answer shape (a template with slots for the numbers in rank
order) using its success frequency estimated on training problems; and the \emph{greedy list}, the fixed order of shapes that
covers the most problems after each draw. The proposal's registered above-chance test (H1, Appendix~\ref{app:hypotheses}) equals coverage for a one-answer policy and is passed trivially by a policy that
answers only after checking, so the mechanism question is asked at the candidate level.
\paragraph{Statistics.}
A trained model is compared with the identically decoded base on the same problems: the pass@k difference is
paired over problems and bootstrapped within strata, with a simultaneous band over all $k$
\citep{yang2026crossover}; the model is \emph{certified ahead} where the band lies above zero and \emph{behind}
where it lies below, and a crossover is certified when both ranges exist. ``Gained / lost'' counts problems one
model solves at least once in $n$ samples and the other never does, read against the same count for the base
against itself across evaluation seeds. The exchange rate $k_{\mathrm{eq}}(k)/k$ is the number of base samples
that match $k$ trained samples. Training seeds are the unit of replication: effects are seed means with $t$
intervals, ablation effects are claimed only beyond the seed spread, and nine confirmatory endpoints fixed
before the data (Appendix~\ref{app:stats}) are tested with a Holm correction.
\paragraph{Inside a sample.}
An extractor lists the \emph{candidates} of a reasoning trace (every arithmetic expression over the given numbers
that the trace evaluates), in order, and whether each hits the target: per sample, the number tried, the rank of
the first hit and whether a hit was followed by a correct answer; across a problem's samples, the distinct
candidates and first-candidate entropy. From these come the first-hit curve (comparable with the base only at the
ranks the base reaches) and the split of the pass@1 gain into \emph{answer format}, \emph{persistence} (candidates
tried before answering) and \emph{proposal quality} (the per-candidate hit rate). The extractor is automatic and
validated in Appendix~\ref{app:extractor}; the \emph{target-swap} test (the same numbers with a different target; the
share of candidates that change) checks it without the extractor.

\section{One model, two verdicts}
\label{sec:results}

\begin{table}[t]
  \centering
  \caption{Main results on 4-number problems (the answer-only 3-number block is Table~\ref{tab:threenum}): pooled
  $n$; lenient score, strict in parentheses for pass@1; ahead / behind: the $k$ ranges certified by the paired band;
  gained / lost: problems solved by one model and never by the other in $n$ samples, with the base-against-base
  noise floor; cut: share of samples at the token cap. Seed rows: ranges over training seeds at $n = 256$ with the
  number of seeds certified.}
  \label{tab:main}
  \footnotesize\compactpendingtrue
\setlength{\tabcolsep}{2.5pt}
\begin{tabular}{lrllllrrr}
\toprule
 & $n$ & pass@1 & @16 & @128 & @1024 & ahead\,/\,behind & gained\,/\,lost & cut \\
\midrule
\multicolumn{9}{l}{\emph{Reasoning prompt, T 0.6 (GRPO at step 400)}} \\
Base & 2048 & \nPassOneBaseFour{} (\nPassOneBaseFourStr{}) & \nPassSixteenBaseFour{} & \nPassOneTwentyEightBaseFour{} & \nPassTenTwentyFourBaseFour{} & -- & noise \nNoiseFloorBaseFour{} & \nTruncBaseFour{} \\
GRPO seed 0 & 2048 & \nPassOneMainFour{} (\nPassOneMainFourStr{}) & \nPassSixteenMainFour{} & \nPassOneTwentyEightMainFour{} & \nPassTenTwentyFourMainFour{} & \nAheadToMainFour{}\,/\,\nBehindFromMainFour{} & \nGainedMainFour{}\,/\,\nLostMainFour{} & \nTruncMainFour{} \\
GRPO seed 1 & 2048 & \nPassOneMainSOneFour{} (\nPassOneMainSOneFourStr{}) & \nPassSixteenMainSOneFour{} & \nPassOneTwentyEightMainSOneFour{} & \nPassTenTwentyFourMainSOneFour{} & \nAheadToMainSOneFour{}\,/\,\nBehindFromMainSOneFour{} & \nGainedMainSOneFour{}\,/\,\nLostMainSOneFour{} & \nTruncMainSOneFour{} \\
GRPO, all seeds & 256 & \nPassOneRangeReasonFour{} & -- & \nPassOneTwentyEightRangeReasonFour{} & -- & \nAheadToRangeReasonFour{}\,/\,\nBehindFromRangeReasonFour{} & -- & -- \\
Base, T 0.3 & 256 & \nKOneBaseTZeroPtThreeFour{} (\nKOneBaseTZeroPtThreeFourStr{}) & -- & -- & -- & -- & -- & \nKTruncBaseTZeroPtThreeFour{} \\
Base, greedy & 1 & \nKOneBaseGreedyFour{} (\nKOneBaseGreedyFourStr{}) & -- & -- & -- & -- & -- & \nKTruncBaseGreedyFour{} \\
\midrule
\multicolumn{9}{l}{\emph{Reasoning prompt, T 1.0}} \\
Base & 2048 & \nPassOneBaseTOneFour{} (\nPassOneBaseTOneFourStr{}) & \nPassSixteenBaseTOneFour{} & \nPassOneTwentyEightBaseTOneFour{} & \nPassTenTwentyFourBaseTOneFour{} & -- & noise \nNoiseFloorBaseTOneFour{} & \nTruncBaseTOneFour{} \\
GRPO seed 0 & 2048 & \nPassOneMainTOneFour{} (\nPassOneMainTOneFourStr{}) & \nPassSixteenMainTOneFour{} & \nPassOneTwentyEightMainTOneFour{} & \nPassTenTwentyFourMainTOneFour{} & \nAheadToMainTOneFour{}\,/\,\nBehindFromMainTOneFour{} & \nGainedMainTOneFour{}\,/\,\nLostMainTOneFour{} & \nTruncMainTOneFour{} \\
GRPO seed 1 & 2048 & \nPassOneMainSOneTOneFour{} (\nPassOneMainSOneTOneFourStr{}) & \nPassSixteenMainSOneTOneFour{} & \nPassOneTwentyEightMainSOneTOneFour{} & \nPassTenTwentyFourMainSOneTOneFour{} & \nAheadToMainSOneTOneFour{}\,/\,\nBehindFromMainSOneTOneFour{} & \nGainedMainSOneTOneFour{}\,/\,\nLostMainSOneTOneFour{} & \nTruncMainSOneTOneFour{} \\
GRPO, all seeds & 1k--2k & \nPassOneRangeReasonTOnePooledFour{} & -- & \nPassOneTwentyEightRangeReasonTOnePooledFour{} & -- & \nAheadToRangeReasonTOnePooledFour{}\,/\,\nBehindFromRangeReasonTOnePooledFour{} & -- & -- \\
seed 2, step 3200 & 1024 & \nPassOneLongSTwoTOneEndFour{} (\nPassOneLongSTwoTOneEndFourStr{}) & \nPassSixteenLongSTwoTOneEndFour{} & \nPassOneTwentyEightLongSTwoTOneEndFour{} & -- & \nAheadToLongSTwoTOneEndFour{}\,/\,\nBehindFromLongSTwoTOneEndFour{} & -- & \nTruncLongSTwoTOneEndFour{} \\
seed 3, step 3200 & 1024 & \nPassOneLongSThreeTOneEndFour{} (\nPassOneLongSThreeTOneEndFourStr{}) & \nPassSixteenLongSThreeTOneEndFour{} & \nPassOneTwentyEightLongSThreeTOneEndFour{} & -- & \nAheadToLongSThreeTOneEndFour{}\,/\,\nBehindFromLongSThreeTOneEndFour{} & -- & \nTruncLongSThreeTOneEndFour{} \\
seed 4, step 3200 & 1024 & \nPassOneLongSFourTOneEndFour{} (\nPassOneLongSFourTOneEndFourStr{}) & \nPassSixteenLongSFourTOneEndFour{} & \nPassOneTwentyEightLongSFourTOneEndFour{} & -- & \nAheadToLongSFourTOneEndFour{}\,/\,\nBehindFromLongSFourTOneEndFour{} & -- & \nTruncLongSFourTOneEndFour{} \\
\midrule
\multicolumn{9}{l}{\emph{Answer-only prompt, T 0.6}} \\
Base & 2048 & \nPassOneDirBaseFour{} (\nPassOneDirBaseFourStr{}) & \nPassSixteenDirBaseFour{} & \nPassOneTwentyEightDirBaseFour{} & \nPassTenTwentyFourDirBaseFour{} & -- & noise \nNoiseFloorDirBaseFour{} & \nTruncDirBaseFour{} \\
GRPO seed 0 & 2048 & \nPassOneDirFour{} (\nPassOneDirFourStr{}) & \nPassSixteenDirFour{} & \nPassOneTwentyEightDirFour{} & \nPassTenTwentyFourDirFour{} & \nAheadToDirFour{}\,/\,\nBehindFromDirFour{} & \nGainedDirFour{}\,/\,\nLostDirFour{} & \nTruncDirFour{} \\
GRPO seed 1 & 2048 & \nPassOneDirSOneFour{} (\nPassOneDirSOneFourStr{}) & \nPassSixteenDirSOneFour{} & \nPassOneTwentyEightDirSOneFour{} & \nPassTenTwentyFourDirSOneFour{} & \nAheadToDirSOneFour{}\,/\,\nBehindFromDirSOneFour{} & \nGainedDirSOneFour{}\,/\,\nLostDirSOneFour{} & \nTruncDirSOneFour{} \\
GRPO, all seeds & 256 & \nPassOneRangeDirectFour{} & -- & \nPassOneTwentyEightRangeDirectFour{} & -- & \nAheadToRangeDirectFour{}\,/\,\nBehindFromRangeDirectFour{} & -- & -- \\
\midrule
\multicolumn{9}{l}{\emph{Answer-only prompt, T 1.0}} \\
Base & 2048 & \nPassOneDirBaseTOneFour{} (\nPassOneDirBaseTOneFourStr{}) & \nPassSixteenDirBaseTOneFour{} & \nPassOneTwentyEightDirBaseTOneFour{} & \nPassTenTwentyFourDirBaseTOneFour{} & -- & noise \nNoiseFloorDirBaseTOneFour{} & \nTruncDirBaseTOneFour{} \\
GRPO seed 0 & 2048 & \nPassOneDirTOneFour{} (\nPassOneDirTOneFourStr{}) & \nPassSixteenDirTOneFour{} & \nPassOneTwentyEightDirTOneFour{} & \nPassTenTwentyFourDirTOneFour{} & \nAheadToDirTOneFour{}\,/\,\nBehindFromDirTOneFour{} & \nGainedDirTOneFour{}\,/\,\nLostDirTOneFour{} & \nTruncDirTOneFour{} \\
GRPO seed 1 & 2048 & \nPassOneDirSOneTOneFour{} (\nPassOneDirSOneTOneFourStr{}) & \nPassSixteenDirSOneTOneFour{} & \nPassOneTwentyEightDirSOneTOneFour{} & \nPassTenTwentyFourDirSOneTOneFour{} & \nAheadToDirSOneTOneFour{}\,/\,\nBehindFromDirSOneTOneFour{} & \nGainedDirSOneTOneFour{}\,/\,\nLostDirSOneTOneFour{} & \nTruncDirSOneTOneFour{} \\
\bottomrule
\end{tabular}

\end{table}

\begin{figure}[t]
  \centering
  \includegraphics[width=\figwidth]{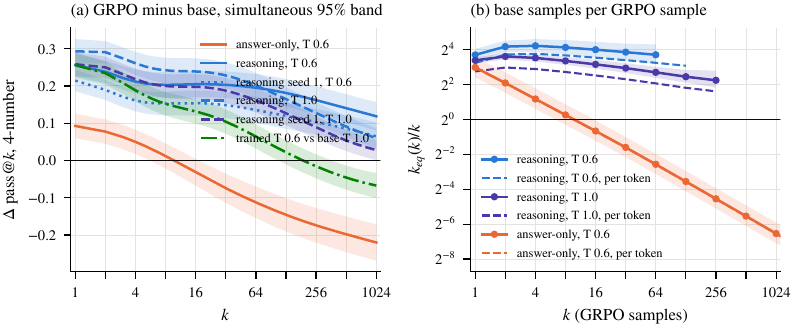}
  \caption{Left: paired difference (GRPO minus base) in pass@k on 4-number problems, with its simultaneous band
  (lenient; both prompts, both decoding temperatures). Right: the sample exchange rate $k_{\mathrm{eq}}(k)/k$, the
  number of base samples one trained sample is worth at each $k$; dashed: at equal generated tokens.}
  \label{fig:diff}
\end{figure}

\subsection{Chance first}
\label{sec:chance}
On 4-number problems, the prior sampler (which never reads the target) reaches pass@256 \nPriorTwoFiftySixFour{} and
pass@512 \nPriorFiveTwelveFour{}. The greedy list of shapes covers \nGreedyTwoFiftySixFour{} of these problems after
256 entries. The base (pooled $n = 2048$) has pass@256 \nPassTwoFiftySixBaseFour{}, behind the prior sampler from
$k = 256$ on. The step-400 reasoning model at default decoding is ahead of the prior sampler at $k = 256$ (\nPassTwoFiftySixMainFour{}) and
behind it at $k = 512$ (\nPassFiveTwelveMainFour{}). Large-$k$ pass@k is within reach of target-blind guessing here.
Comparisons below are paired against the identically decoded base at $k \le n/2$. The registered above-chance test
(H1) gives \nAboveLuckPriorMainFour{} for the reasoning model and \nAboveLuckPriorDirFour{} for the answer-only model (Appendix~\ref{app:hypotheses}).

\subsection{Answer-only prompt: collapse onto one better-informed answer}
\label{sec:direct}
GRPO raises pass@1 from \nPassOneDirBaseFour{} to \nPassOneDirFour{} and lowers pass@1024 from
\nPassTenTwentyFourDirBaseFour{} to \nPassTenTwentyFourDirFour{}; the curve is flat from pass@16 on, and
\nModalShareDirFourStr{} of a problem's samples fall on its modal answer (base \nModalShareDirBaseFourStr{}). The base
is certified ahead from $k = \nBehindFromDirFour{}$ on (seeds: \nBehindFromRangeDirectFour{}); \alt{directCross}{all}{every
seed}\alt{directCross}{some}{\nSeedsCrossoverDirectFour{} of \nSeedsDirect{} seeds} and every checkpoint from step 50 has
a certified crossover, also at temperature \cTOne{} (base ahead from $k = \nBehindFromDirTOneFour{}$). The
\nSetXFourDirectProblems{} problems seed 0 lost at $n = 256$, resampled 2048 times, are solved by the base in
\nSetXFourDirectBaseSolved{} cases and by the trained model in \nSetXFourDirectDirectLostFourHundredSolved{}. The
surviving answer is not the base's modal answer; it is correct for \nModalCorrectDirFourStr{} of the problems (base
\nModalCorrectDirBaseFourStr{}), hits \nLiftPriorDirFourStr{} times as often as the prior sampler (base
\nLiftPriorDirBaseFourStr{}), and changes with the target in \nSwapSDirFour{} of the cases (base \nSwapSDirBaseFour{}):
a move to one answer that reads the target more, not a sharpening of the base's own distribution.

\subsection{Reasoning prompt: the whole curve}
\label{sec:reason}
The same recipe raises pass@1 from \nPassOneBaseFour{} to \nPassOneMainFour{} (strict \nPassOneBaseFourStr{} to
\nPassOneMainFourStr{}) and pass@1024 from \nPassTenTwentyFourBaseFour{} to \nPassTenTwentyFourMainFour{}. The paired
difference is \nDiffOneMainFour{} at $k = 1$ and \nDiffOneTwentyEightMainFour{} at $k = 128$, and the model is
certified ahead at every $k$ up to \nAheadToMainFour{} (Figure~\ref{fig:diff}). Across five training seeds, pass@1
ranges over \nPassOneRangeReasonFour{}. All five are certified ahead at $k = 128$, and none has a crossover
(seed-level gain \nSeedDiffOneTwentyEightReasonFour{} at $k = 128$, Holm $p$ \nConfReasonOneTwentyEightHolm{}). The
verdict does not turn on the base's decoding. Temperature \cTOne{} is the base's best large-$k$ decoding (pass@1024
\nPassTenTwentyFourBaseTOneFour{}), in line with \citet{orly2026temperature}, who find for the same model on MATH-500
that the pass@$K$-optimal temperature rises with the sampling budget and reaches \cTOne{} at $K = 1024$. Decoded the same way, the model reaches \nPassTenTwentyFourMainTOneFour{} and is
certified ahead at every $k$ up to \nAheadToMainTOneFour{}; \alt{rule5}{a}{every seed is certified ahead at every
$k \le 512$ under both scores}\alt{rule5}{b}{a seed has a certified crossover}\alt{rule5}{c}{the lead is certified up
to $k = 128$ in every seed and unresolved beyond}. The exchange rate (Figure~\ref{fig:diff}, right) decays with $k$:
a lead that narrows but does not close.

\subsection{What was within the base's reach}
\label{sec:reach}

\begin{figure}[t]
  \centering
  \includegraphics[width=\figwidth]{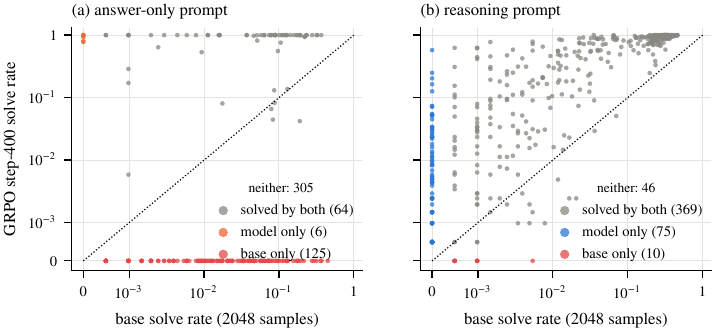}
  \caption{Per-problem solve rate of GRPO at step 400 against the base on the 500 4-number problems (pooled
  $n = 2048$, strict; zero drawn at the left and bottom edges; dotted: equal rates). (a) Answer-only: most problems the
  base solves fall to zero (red) or to one fixed answer. (b) Reasoning: almost every problem moves up, and the
  problems only the trained model solves (blue) sit where the base's rate is below $1/2048$.}
  \label{fig:reach}
\end{figure}

Figure~\ref{fig:reach} shows the two verdicts problem by problem. At matched $n = 2048$ (strict), the reasoning model
solves \nReachModelOnlyMainFourStr{} problems the base never does and loses \nReachBaseOnlyMainFourStr{}, with
\nReachCertifiedLossesMainFourStr{} certified losses (noise floor \nNoiseFloorBaseFourStr{}); the answer-only model
gains \nReachModelOnlyDirFour{} and loses \nReachBaseOnlyDirFour{}. Much of the apparent new reach at $n = 256$ is
sampling: of the \nSetESevenProblems{} problems the base never solved in 256 samples but some checkpoint of the main
run did, the base solves \nSetESevenBaseSolvedStr{} with 2048 samples and \nSetESevenMainGainedFourHundredModelOnlyStr{}
stay model-only, while the \nSetXFourReasonProblems{} problems a reasoning run lost at $n = 256$ are not lost at
$n = 2048$. \alt{cSixReach}{notnew}{By the rule fixed before the data, the gain is sample efficiency within the base's
reach, not new reach.}\alt{cSixReach}{sampleeff}{By the rule fixed before the data, the gain is both: a large gain in
sample efficiency within the base's reach, and a smaller set of problems the base does not reach in 2048 samples at
either temperature.}

\section{Inside a sample: mostly persistence}
\label{sec:mechanism}

\begin{figure}[t]
  \centering
  \includegraphics[width=\figwidth]{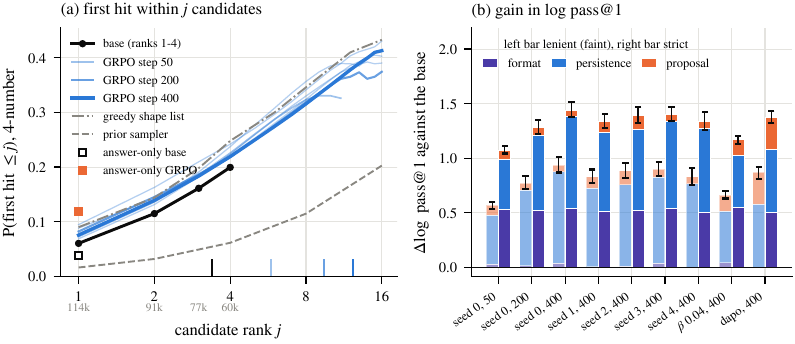}
  \caption{Left: probability of a first hit within the first $j$ candidates of a reasoning sample (4-number
  problems, automatic extraction): the base (to the ranks it reaches, with at-risk counts), GRPO at steps 50, 200
  and 400 (all seeds faint), the greedy list and the prior sampler; answer-only models as points at $j = 1$; marks at
  each model's mean number of candidates. Right: the gain in $\log$ pass@1 over the base, split into answer format,
  persistence and proposal quality; seed mean with its interval.}
  \label{fig:mechanism}
\end{figure}

A reasoning sample is a short search: propose, evaluate, compare with the target, answer or propose again (Table~\ref{tab:inside}, Appendix~\ref{app:robust}). The base tries \nCandsBase{} candidates per 4-number sample.
The step-400 model tries \nCandsMainFourHundred{} (seeds \nCandsRange{}) at \nTokPerCandMainFourHundred{} tokens each
(base \nTokPerCandBase{}). The probability that some candidate hits rises from \nPHitBase{} to \nPHitMainFourHundred{}.
Given a hit, the probability of a correct answer rises from \nSelectionBase{} to \nSelectionMainFourHundred{}.
The trained model answers when it has a hit and keeps going otherwise, so \nTruncSearchMainFourHundred{} of its
samples reach the cap and its wrong-value answers almost vanish.

\paragraph{Three parts of the gain.}
We split the gain in $\log$ pass@1 into \emph{answer format}, \emph{persistence} and \emph{proposal quality},
factoring pass@1 into the probabilities of a valid answer, a hit among tried candidates, and selecting a hit.
Persistence is the hit probability at the trained model's candidate count with the base's per-candidate hit rate;
proposal quality is the rest. The terms are \nDecFormat{}, \nDecPersistence{} and \nDecProposal{} over the seeds
(Figure~\ref{fig:mechanism}, right); that is, \nDecPersistenceShare{} from persistence, \nDecProposalShare{} from better
proposals and \nDecFormatShare{} from format. Persistence is the largest term in every seed. At ranks the base
reaches, the trained model is \nFirstHitRelOne{} more likely to have hit within one candidate and \nFirstHitRelFour{}
within four (Figure~\ref{fig:mechanism},
left)\alt{rule9margin}{about}{, within the margin at which we call proposals about as good as
the base's}\alt{rule9margin}{rise}{, a rise beyond the margin at which we would call proposals about as good}. The gap
opens at ranks the base never reaches. By step 50, the policy already answers only after a hit (selection
\nSelectionMainFifty{}). From there to step 400, candidates increase and tokens per candidate fall
(\nTokPerCandMainFifty{} to \nTokPerCandMainFourHundred{}).

\paragraph{Without the extractor.}
Given the same numbers with a different target, \nSwapSMainFour{} of the step-400 model's candidates change, against
\nSwapSBaseFour{} of the base's\alt{rule9target}{reads}{}\alt{rule9target}{not}{ (not above the base by the rule fixed in
advance)}\alt{rule9target}{mixed}{ (seeds on both sides of the rule)}: the trace reads the target more. Asked for an
answer alone, the reasoning-trained weights hit \nLiftPriorSingleMainAsdirectFourHundred{} times as often as the prior
sampler (base \nLiftPriorSingleDirectBase{}), so part of what training taught is in the proposal. And the base's
per-token negative log-likelihood is \nNllMainFourHundredFour{} nats higher for the trained models' correct
completions than for its own (Appendix~\ref{app:training}): the trained traces are not a reweighting of what the base
already writes.
Appendix~\ref{app:trace} shows one trace pair. Table~\ref{tab:hypotheses} gives the registered Shapley split (H2),
which credits more to skill. The extractor's validation is in Appendix~\ref{app:extractor}.

\section{Budget, format and training time}
\label{sec:budget}

\begin{figure}[t]
  \centering
  \includegraphics[width=\figwidth]{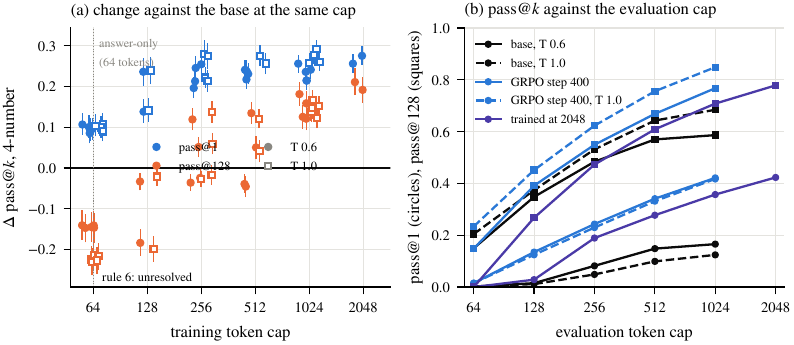}
  \caption{Left: change in 4-number pass@1 and pass@128 against the base at the same cap, as a function of the
  training cap (64 tokens with the answer-only prompt, marked; 128 to 2048 with the reasoning prompt), per seed and
  at both decoding temperatures. Right: pass@1 and pass@128 of the base at both temperatures, of the step-400 model
  and of the model trained at 2048 tokens, against the evaluation cap.}
  \label{fig:budget}
\end{figure}

\paragraph{Truncation is censoring.}
A trained reasoning sample that runs into the cap has been stopped, not refuted. Of the step-400 model's samples,
\nTruncMainFour{} are cut at 1024 tokens (base \nTruncBaseFour{}). With a 2048-token cap, the same weights reach
pass@1 \nKOneMainLTwoKFourHundredFour{} and pass@128 \nKOneTwentyEightMainLTwoKFourHundredFour{} (from
\nKOneMainFourHundredFour{} and \nKOneTwentyEightMainFourHundredFour{}), while the base does not move
(\nKOneTwentyEightBaseLTwoKFour{}). Against the evaluation cap (Figure~\ref{fig:budget}, right), the base saturates
early and the trained model keeps rising. A fixed cap measures the trained model with its search cut off.

\paragraph{The training cap decides the verdict.}
Changing only the completion cap during training gives a dose--response (Figure~\ref{fig:budget}, left). The change in
pass@128 against the base at the same cap is \nTrendOneTwentyEightLenOneTwentyEightFourHundred{} at 128 tokens,
\nTrendTenTwentyFourMainFourHundred{} at 1024 and \nTrendTwentyFortyEightLenTwoKFourHundred{} at 2048 (rank correlation
with the log cap \nTrendSpearman{}, permutation $p$ \nTrendP{}). At 128 tokens, the seeds diverge.
Seed 0 still reasons (\nKTruncLenOneTwentyEightFourHundredFour{} cut) and loses coverage. Seed 1 collapses to
\nKTokensLenOneTwentyEightSOneFourHundredFour{}-token answers with one answer per problem, the answer-only outcome under the
reasoning prompt. \alt{rule6}{budget}{By the rule fixed in advance, both collapse: the budget, not the format, turns
expansion into collapse.}\alt{rule6}{format}{By the rule fixed in advance, neither collapses: the format or the missing
reward must explain the answer-only collapse.}\alt{rule6}{unresolved}{By the rule fixed in advance, the arm is
unresolved, leaving the cause open.} The starting reward is a confound, since at 128 tokens the base's pass@1 is
\nKOneBaseLOneTwentyEightFour{}. Training at 2048 tokens gives about what the 1024-trained weights give at the same
evaluation cap: the policy grows into whatever cap training gives it.

\paragraph{Training time.}
Whereas pass@1 keeps rising to step 400 in every reasoning run, pass@128 stops rising early in some (Figure~\ref{fig:dynamics}, Appendix~\ref{app:robust}). Between steps 200 and 400, the pooled change in the two main
seeds is \nLateBootLateMainFour{}, and three fresh seeds trained to 3200 steps give \nLateBootLateFreshFour{} at
$k = 128$ against step 200\alt{rule7}{narrowing}{, a certified narrowing}\alt{rule7}{change}{: by the rule fixed in
advance, a change, not a certified narrowing}. Eight times the training does not bring the base back: at step 3200
and temperature \cTOne{}, the three seeds reach pass@128 \nPassOneTwentyEightLongSTwoTOneEndFour{},
\nPassOneTwentyEightLongSThreeTOneEndFour{} and \nPassOneTwentyEightLongSFourTOneEndFour{} (base
\nPassOneTwentyEightBaseTOneFour{}), certified ahead up to $k =
\nAheadToLongSTwoTOneEndFour{}$, \nAheadToLongSThreeTOneEndFour{} and \nAheadToLongSFourTOneEndFour{} of $n = 1024$. The
policy narrows what it tries first (entropy of the first candidate \nFirstEntropyBase{} to
\nFirstEntropyMainFourHundred{} nats) while widening how far it searches (distinct candidates in 256 samples
\nUnionBase{} to \nUnionMainFourHundred{}).

\section{Robustness and scope}
\label{sec:robustness}

\begin{figure}[t]
  \centering
  \includegraphics[width=\figwidth]{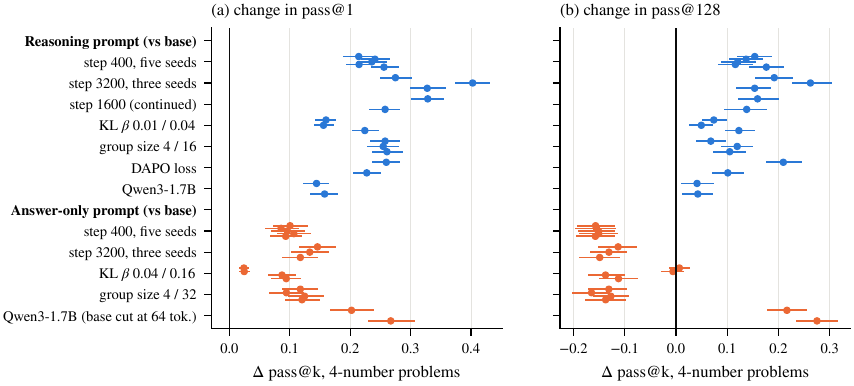}
  \caption{Every training run against its identically prompted base: change in 4-number pass@1 (a) and pass@128 (b),
  one point per run (single evaluations, $n = 256$, lenient), 95-percent paired problem-bootstrap intervals. Blue:
  reasoning prompt; orange: answer-only prompt. The \QwenLarge{} answer-only base produces no answer within 64 tokens,
  so that row is ahead by construction.}
  \label{fig:knobs}
\end{figure}

Figure~\ref{fig:knobs} puts every training run on one axis. With the reasoning prompt, every run lies right of zero
in both panels, including three seeds at step 3200, the continuations to step 1600, the DAPO loss
\alt{lossDapo}{same}{(within the seed spread)}\alt{lossDapo}{differs}{(beyond the seed spread)} and \QwenLarge{}:
no knob we varied turns expansion into narrowing, and KL only scales both gains down. With the answer-only prompt,
every \QwenSmall{} run gains pass@1 and loses pass@128, except under the strongest KL term ($\beta = \cBetaHuge{}$),
which keeps the base's coverage, with almost none of the gain. At \QwenLarge{}, the answer-only base produces no
answer within 64 tokens (\nKTruncQSeventeenDirectBaseFour{} cut); the trained model still ends with one answer per
problem (pass@1 \nKOneQSeventeenDirectFourHundredFour{}, pass@128
\nKOneTwentyEightQSeventeenDirectFourHundredFour{}).  Table~\ref{tab:robust} (Appendix~\ref{app:robust}) adds the
evaluation-cap, temperature\alt{ruleTen}{t1}{ (a hotter base, \cTHotA{} or \cTHotB{}, does not beat the \cTOne{}
curve)}\alt{ruleTen}{hotter}{ (a hotter base gains at large $k$)} and prompt-only controls.

\paragraph{Limits.}
One task, one prompt per format, one learning rate, one algorithm. Every result is conditional on its token cap and
bounded by $k \le n/2$. The candidate-level numbers rest on an automatic extractor (Appendix~\ref{app:extractor}). The
dev split was fixed before training but also used for the pilot. We therefore registered the three headline claims
again and tested them on 745 problems generated after training from outside the training file.
All three hold (Appendix~\ref{app:fresh}).

\section{Conclusion}
\label{sec:conclusion}
One model, one task, one recipe: two output formats give two opposite pass@k verdicts, each certified in every seed.
With answer-only outputs, GRPO collapses onto one better-informed answer and the base overtakes it at small $k$. With
a reasoning prompt, GRPO is ahead at every $k$ we can measure, at either decoding temperature and after eight times
the training. In both, what changes is how a sample is spent. A pass@k comparison meant to settle whether RLVR
sharpens or expands should report a chance curve, the base at its best decoding, the per-sample budget, and a
comparison at equal tokens or candidates: each can move or remove the crossover.

\label{page:endbody}%

\section*{Author contributions}
\label{sec:contributions}
Zhenhao Zhang led the project: the research question and design, the training and evaluation infrastructure, all
GRPO runs and evaluations, the chance baselines and the statistical protocol, and the overall direction of the
analysis and the writing. Xinyi Yang was responsible for the paper: the text, the figures and tables, and the
related-work section. Hancen Fan was responsible for the analysis: the candidate extractor and its validation, the
candidate-level decomposition, the robustness checks, and the remaining engineering. Xinyi Yang and Hancen Fan
were the two annotators of the extractor validation (Appendix~\ref{app:extractor}): each labelled the traces
alone, and they adjudicated their differences together.

\bibliographystyle{plainnat}
\bibliography{refs}
\label{page:endrefs}

\appendix

\newpage
\section*{Appendix}\suppressfloats[t]%
\section{Registered hypotheses}
\label{app:hypotheses}
The proposal registered five hypotheses with refutation rules before any GPU run; Table~\ref{tab:hypotheses} lists
them with their verdicts. H1 (sharpening) predicted that GRPO raises pass@1 but leaves coverage above the
target-blind prior unchanged within a fixed window in both formats. It is refuted in reasoning mode
(\nAboveLuckPriorMainFour{}), and its answer-only verdict is in the table. The above-chance test cannot judge a
trained policy on its own. For a policy with one answer per problem, the test equals coverage itself. If a policy
answers only after checking a candidate, it passes the test whatever its proposals are worth.
Section~\ref{sec:mechanism} therefore asks the question at the candidate level. H2 (search) attributed more than half
of the reasoning-mode gain to validity and breadth under a registered Shapley split over validity, per-candidate
accuracy and the number of candidates. The sequential split of Section~\ref{sec:mechanism} is reported next to it. H3
(mode) predicted that answer-only training loses more above-chance coverage than reasoning-mode training. H4 (knobs)
predicted that larger $G$ and $\beta > 0$ lose less. H5 (shape collapse) predicted that answer-only GRPO raises
3-number pass@1 by concentrating on frequent shapes, with its own-shape lift staying below two. The lift does stay
below two, but H5 is refuted by its second clause. On 3-number problems, the share solved above the model's own-shape
null grows by \nOwnCovChangeDirThreeStr{} (seed 0) and \nOwnCovChangeDirSOneThreeStr{} (seed 1), so the answer-only
gain is not only a shift toward frequent shapes.
\begin{table}[tbp]
  \centering
  \caption{Registered hypotheses (proposal, 11/07) with their refutation rules and verdicts.}
  \label{tab:hypotheses}
  \scriptsize\compactpendingtrue
\setlength{\tabcolsep}{3pt}
\begin{tabular}{l>{\raggedright\arraybackslash}p{2.8cm}>{\raggedright\arraybackslash}p{1.6cm}>{\raggedright\arraybackslash}p{3.6cm}>{\raggedright\arraybackslash}p{3.2cm}}
\toprule
 & registered prediction (short) & refuted if & measured & verdict \\
\midrule
H1, reasoning & above-luck coverage (prior null) unchanged & CI leaves $\pm 0.05$ & \nTAboveLuckMainFourHundredReasonSingle{} \nTAboveLuckMainFourHundredReasonSingleCI{}; \nTAboveLuckMainSOneFourHundredReasonSingle{} \nTAboveLuckMainSOneFourHundredReasonSingleCI{} & refuted \\
H1, answer-only & same & same & \nTAboveLuckDirectFourHundredDirectSingle{} \nTAboveLuckDirectFourHundredDirectSingleCI{}; \nTAboveLuckDirectSOneFourHundredDirectSingle{} \nTAboveLuckDirectSOneFourHundredDirectSingleCI{} & not refuted \\
H2 & validity and breadth explain more than half of the gain in log pass@1 & v+M share at most 0.5 & \nHTwoShareMainFourHundred{} \nHTwoShareMainFourHundredCI{}; \nHTwoShareMainSOneFourHundred{} \nHTwoShareMainSOneFourHundredCI{} & refuted \\
H3 & answer-only loses more above-luck coverage than reasoning & (direction) & reasoning \nAboveLuckPriorMainFour{}; answer-only \nAboveLuckPriorDirFour{} (pooled n 2048) & see Section~\ref{sec:results} \\
H4 & larger $G$ and $\beta > 0$ lose less coverage & effect beyond the seed gap & $\beta$ 0.04 at 128: \nAblBetaFourOneTwentyEightReasonFour{} \nAblBetaFourOneTwentyEightReasonFourCI{}; $G$ 16: \nAblGSixteenOneTwentyEightReasonFour{} \nAblGSixteenOneTwentyEightReasonFourCI{} & see Section~\ref{sec:budget} \\
H5 & answer-only gains on 3-number problems come from frequent shapes (lift over own shapes below 2) & lift reaches 2 or own-null coverage grows & 3-number lift, pooled seeds: \nLiftOwnDirThreeStr{} \nLiftOwnDirThreeStrCI{}; \nLiftOwnDirSOneThreeStr{} \nLiftOwnDirSOneThreeStrCI{}; base \nLiftOwnDirBaseThreeStr{} & refuted: lift below 2, but own-null coverage grows (\nOwnCovChangeDirThreeStr{} \nOwnCovChangeDirThreeStrCI{}; \nOwnCovChangeDirSOneThreeStr{} \nOwnCovChangeDirSOneThreeStrCI{}) \\
\bottomrule
\end{tabular}

\end{table}

\section{Fresh confirmation split}
\label{app:fresh}
We ran the pilot and made every analysis choice on the dev split. Before drawing a single sample, we therefore
registered three claims (\texttt{docs/fresh\_split\_prereg.md}) and tested them on a new split. This split has 245
three-number and 500 four-number problems with numbers drawn uniformly from 1 to 99 and the target from 10 to 100. We
kept only solvable problems not in the training file. Their number and target distributions and exact guessing-floor
rates match the dev split's. The models are the step-400 checkpoints (reasoning seeds 0 and 1, answer-only seed 4).
Sampling, nulls and the paired simultaneous band follow the main text (strict score, 4-number problems). The claims
were: (1) the reasoning model is certified ahead of its base at every $k \le n/2$ and the base is never
certified ahead; (2) the answer-only model is ahead at $k = 1$ and the base is certified ahead from some $k \le 128$
on; (3) at temperature \cTOne{} for both, the reasoning model is certified ahead at every $k \le n/2$. All three hold
(Table~\ref{tab:fresh}). The levels are close to the dev split's, and the trained reasoning model is again truncated
by the cap in \nFrTruncMainNFour{} of its 4-number samples.
\begin{table}[tbp]
  \centering
  \caption{Fresh split, 4-number problems, strict score: pass@1 and pass@128 of the base $\to$ the trained model, the
  largest $K$ with the trained model certified ahead at every $k \le K$ ($K \le n/2$), and the $k$ from which the base
  is certified ahead. Pooled evaluations (four eval seeds) have $n = 1024$; single ones have $n = 256$. All three
  registered claims hold.}
  \label{tab:fresh}
  \footnotesize\setlength{\tabcolsep}{3pt}
  \begin{tabular}{llrccrr}
    \toprule
    claim & comparison & $n$ & pass@1 & pass@128 & ahead to & base ahead from \\
    \midrule
    1 & reasoning, seed 0 & 1024 & \nFrPassOneBaseNFour{} $\to$ \nFrPassOneMainNFour{} & \nFrPassOneTwentyEightBaseNFour{} $\to$ \nFrPassOneTwentyEightMainNFour{} & \nFrAheadToMainNFour{} & \nFrBehindFromMainNFour{} \\
    1 & reasoning, seed 1 & 256 & \nFrPassOneBaseSmallFour{} $\to$ \nFrPassOneMainSOneFour{} & \nFrPassOneTwentyEightBaseSmallFour{} $\to$ \nFrPassOneTwentyEightMainSOneFour{} & \nFrAheadToMainSOneFour{} & \nFrBehindFromMainSOneFour{} \\
    2 & answer-only, seed 4 & 1024 & \nFrPassOneDirBaseNFour{} $\to$ \nFrPassOneDirNFour{} & \nFrPassOneTwentyEightDirBaseNFour{} $\to$ \nFrPassOneTwentyEightDirNFour{} & \nFrAheadToDirNFour{} & \nFrBehindFromDirNFour{} \\
    3 & reasoning, $T$ \cTOne{} & 256 & \nFrPassOneBaseTOneFour{} $\to$ \nFrPassOneMainTOneFour{} & \nFrPassOneTwentyEightBaseTOneFour{} $\to$ \nFrPassOneTwentyEightMainTOneFour{} & \nFrAheadToMainTOneFour{} & \nFrBehindFromMainTOneFour{} \\
    \bottomrule
  \end{tabular}
\end{table}

\paragraph{Deviations from the proposal.} The proposal planned one rented A100 and 21--49 GPU-hours. We used about
\cGpuHours{} GPU-hours on eight A100s, covering the extra seeds, the 1600- and 3200-step runs, the token-cap, loss, KL
and group-size grids and the \QwenLarge{} runs. The proposal planned a test set reserved before training, but none was
reserved. The fresh split above, drawn after training from outside the training file, takes its place. Above-luck
coverage uses one fixed threshold, $p < 10^{-4}$ per problem, instead of a Bonferroni level per stratum. The extractor
is validated on 120 traces instead of 100.

\section{Reach of the base}
\label{app:reach}
\begin{figure}[tbp]
  \centering
  \includegraphics[width=\figwidth]{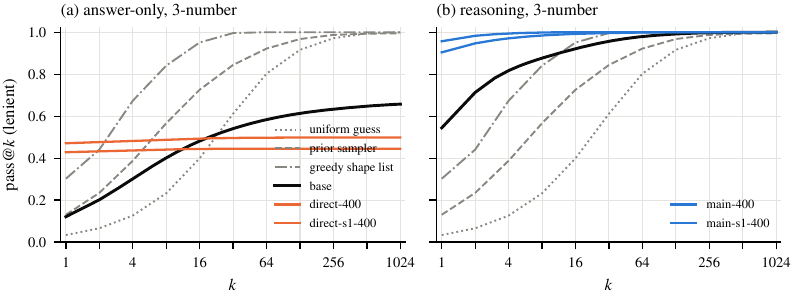}
  \caption{pass@k on 3-number problems, both prompts: the stratum is saturated at large $k$ for every sampler, so it
  shows the pass@1 effect of training and the answer-only collapse but no coverage effect.}
  \label{fig:threenum}
\end{figure}

For each model and both decoding temperatures of the base, Table~\ref{tab:reach} gives the counts at matched $n$
(model-only, base-only, both and neither), the certified per-problem gains and losses, the base-against-base noise
distribution over evaluation seeds, and the resampled sets. These are the problems the main run gained at $n = 256$
and those each run lost, sampled 2048 times by the base and by the model. Table~\ref{tab:threenum} and
Figure~\ref{fig:threenum} show the 3-number stratum, where the base already solves almost every problem by $k = 256$
and the greedy list reaches every problem early. Training raises pass@1 there in both formats, and the answer-only
collapse appears as a loss of pass@k at large $k$, but no coverage effect can be measured.
\begin{table}[tbp]
  \centering
  \caption{Reach at matched $n$ (4-number problems): counts of problems solved only by the model, only by the base, by
  both and by neither; certified gains and losses; noise floor; and the resampled gained and lost sets.}
  \label{tab:reach}
  \scriptsize\compactpendingtrue
\setlength{\tabcolsep}{3pt}
\begin{tabular}{lrrrrrrrr}
\toprule
 & $n$ & model only & base only & both & neither & BH model & BH base & ratio $>$ 1 \\
\midrule
\multicolumn{9}{l}{\emph{Pairs (8 eval seeds per side)}} \\
Reasoning seed 0, T 0.6 & \nReachNMain{} & \nReachModelOnlyMainFourStr{} & \nReachBaseOnlyMainFourStr{} & \nReachBothMainFourStr{} & \nReachNeitherMainFourStr{} & \nReachBhModelOnlyMainFourStr{} & \nReachBhBaseOnlyMainFourStr{} & \nReachRatioAboveOneMainFourStr{} \\
Reasoning seed 0, T 1.0 & \nReachNMainTOne{} & \nReachModelOnlyMainTOneFourStr{} & \nReachBaseOnlyMainTOneFourStr{} & \nReachBothMainTOneFourStr{} & \nReachNeitherMainTOneFourStr{} & \nReachBhModelOnlyMainTOneFourStr{} & \nReachBhBaseOnlyMainTOneFourStr{} & \nReachRatioAboveOneMainTOneFourStr{} \\
Reasoning seed 1, T 0.6 & \nReachNMainSOne{} & \nReachModelOnlyMainSOneFourStr{} & \nReachBaseOnlyMainSOneFourStr{} & \nReachBothMainSOneFourStr{} & \nReachNeitherMainSOneFourStr{} & \nReachBhModelOnlyMainSOneFourStr{} & \nReachBhBaseOnlyMainSOneFourStr{} & \nReachRatioAboveOneMainSOneFourStr{} \\
Reasoning seed 1, T 1.0 & \nReachNMainSOneTOne{} & \nReachModelOnlyMainSOneTOneFourStr{} & \nReachBaseOnlyMainSOneTOneFourStr{} & \nReachBothMainSOneTOneFourStr{} & \nReachNeitherMainSOneTOneFourStr{} & \nReachBhModelOnlyMainSOneTOneFourStr{} & \nReachBhBaseOnlyMainSOneTOneFourStr{} & \nReachRatioAboveOneMainSOneTOneFourStr{} \\
Answer-only seed 0, T 0.6 & \nReachNDir{} & \nReachModelOnlyDirFourStr{} & \nReachBaseOnlyDirFourStr{} & \nReachBothDirFourStr{} & \nReachNeitherDirFourStr{} & \nReachBhModelOnlyDirFourStr{} & \nReachBhBaseOnlyDirFourStr{} & \nReachRatioAboveOneDirFourStr{} \\
Answer-only seed 0, T 1.0 & \nReachNDirTOne{} & \nReachModelOnlyDirTOneFourStr{} & \nReachBaseOnlyDirTOneFourStr{} & \nReachBothDirTOneFourStr{} & \nReachNeitherDirTOneFourStr{} & \nReachBhModelOnlyDirTOneFourStr{} & \nReachBhBaseOnlyDirTOneFourStr{} & \nReachRatioAboveOneDirTOneFourStr{} \\
\midrule
 & problems & base solved & model solved & model only & base only & neither & & \\
\midrule
E7 gained set, seed 0 & \nSetESevenProblems{} & \nSetESevenBaseSolvedStr{} & \nSetESevenMainGainedFourHundredSolvedStr{} & \nSetESevenMainGainedFourHundredModelOnlyStr{} & \nSetESevenMainGainedFourHundredBaseOnlyStr{} & \nSetESevenMainGainedFourHundredNeitherStr{} &  &  \\
X4 lost set, seed 0 & \nSetXFourReasonProblems{} & \nSetXFourReasonBaseSolvedStr{} & \nSetXFourReasonMainLostFourHundredSolvedStr{} & \nSetXFourReasonMainLostFourHundredModelOnlyStr{} & \nSetXFourReasonMainLostFourHundredBaseOnlyStr{} & \nSetXFourReasonMainLostFourHundredNeitherStr{} &  &  \\
X4 lost set, seed 1 & \nSetXFourReasonProblems{} & \nSetXFourReasonBaseSolvedStr{} & \nSetXFourReasonMainSOneLostFourHundredSolvedStr{} & \nSetXFourReasonMainSOneLostFourHundredModelOnlyStr{} & \nSetXFourReasonMainSOneLostFourHundredBaseOnlyStr{} & \nSetXFourReasonMainSOneLostFourHundredNeitherStr{} &  &  \\
X4 lost set, answer-only & \nSetXFourDirectProblems{} & \nSetXFourDirectBaseSolvedStr{} & \nSetXFourDirectDirectLostFourHundredSolvedStr{} & \nSetXFourDirectDirectLostFourHundredModelOnlyStr{} & \nSetXFourDirectDirectLostFourHundredBaseOnlyStr{} & \nSetXFourDirectDirectLostFourHundredNeitherStr{} &  &  \\
\midrule
 & \multicolumn{8}{l}{share of the bin the trained model never solves (bins by the base at T 1.0 or T 0.6)} \\
 & 0 & (0, 1/64] & (1/64, 1/8] & (1/8, 1/2] & (1/2, 1] & & & \\
\midrule
Reasoning, seed 0 (T 1.0 bins) & \nDroppedReasonBinZeroFour{} & \nDroppedReasonBinLowFour{} & \nDroppedReasonBinMidFour{} & \nDroppedReasonBinHighFour{} & \nDroppedReasonBinTopFour{} &  &  &  \\
Answer-only, seed 0 (T 1.0 bins) & \nDroppedDirectBinZeroFour{} & \nDroppedDirectBinLowFour{} & \nDroppedDirectBinMidFour{} & \nDroppedDirectBinHighFour{} & empty &  &  &  \\
Reasoning, seed 0 (T 0.6 bins) & \nDroppedTZeroSixReasonBinZeroFour{} & \nDroppedTZeroSixReasonBinLowFour{} & \nDroppedTZeroSixReasonBinMidFour{} & \nDroppedTZeroSixReasonBinHighFour{} & \nDroppedTZeroSixReasonBinTopFour{} &  &  &  \\
Answer-only, seed 0 (T 0.6 bins) & \nDroppedTZeroSixDirectBinZeroFour{} & \nDroppedTZeroSixDirectBinLowFour{} & \nDroppedTZeroSixDirectBinMidFour{} & \nDroppedTZeroSixDirectBinHighFour{} & empty &  &  &  \\
\bottomrule
\end{tabular}

\end{table}
\begin{table}[tbp]
  \centering
  \caption{Answer-only prompt on 3-number problems: the block of Table~\ref{tab:main} not needed in the main text,
  with the same columns.}
  \label{tab:threenum}
  \footnotesize\compactpendingtrue
\setlength{\tabcolsep}{2.5pt}
\begin{tabular}{lrllllrrr}
\toprule
 & $n$ & pass@1 & @16 & @128 & @1024 & ahead\,/\,behind & gained\,/\,lost & cut \\
\midrule
\multicolumn{9}{l}{\emph{Answer-only prompt, 3-number problems, T 0.6}} \\
Base & 2048 & \nPassOneDirBaseThree{} (\nPassOneDirBaseThreeStr{}) & \nPassSixteenDirBaseThree{} & \nPassOneTwentyEightDirBaseThree{} & \nPassTenTwentyFourDirBaseThree{} & -- & noise \nNoiseFloorDirBaseThree{} & \nTruncDirBaseThree{} \\
GRPO seed 0 & 2048 & \nPassOneDirThree{} (\nPassOneDirThreeStr{}) & \nPassSixteenDirThree{} & \nPassOneTwentyEightDirThree{} & \nPassTenTwentyFourDirThree{} & \nAheadToDirThree{}\,/\,\nBehindFromDirThree{} & \nGainedDirThree{}\,/\,\nLostDirThree{} & \nTruncDirThree{} \\
GRPO seed 1 & 2048 & \nPassOneDirSOneThree{} (\nPassOneDirSOneThreeStr{}) & \nPassSixteenDirSOneThree{} & \nPassOneTwentyEightDirSOneThree{} & \nPassTenTwentyFourDirSOneThree{} & \nAheadToDirSOneThree{}\,/\,\nBehindFromDirSOneThree{} & \nGainedDirSOneThree{}\,/\,\nLostDirSOneThree{} & \nTruncDirSOneThree{} \\
\bottomrule
\end{tabular}

\end{table}

\section{Candidate-level table, robustness table and training dynamics}
\label{app:robust}
\begin{figure}[tbp]
  \centering
  \includegraphics[width=\figwidth]{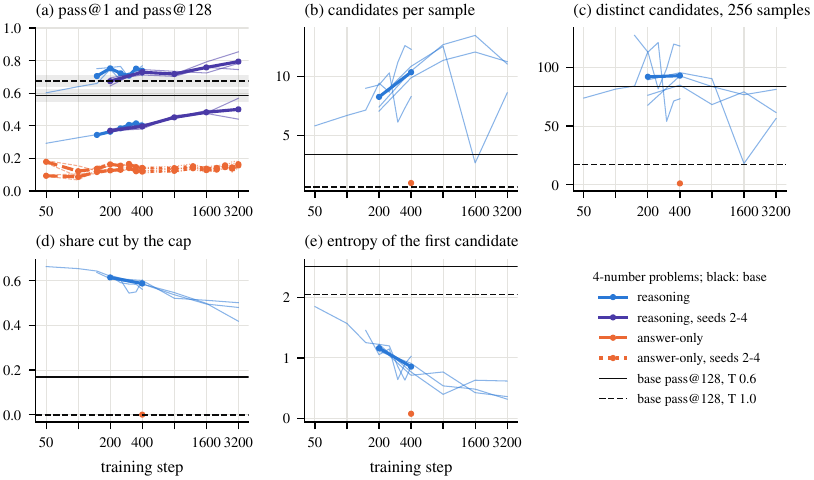}
  \caption{Against training step (log axis; seed mean with per-seed lines; 4-number problems): (a) pass@1 and
  pass@128, with the base's pass@128 at both temperatures as bands and the answer-only runs dashed; (b) candidates
  per sample and distinct candidates in 256 samples, with the base's values as lines; (c) share of samples cut by
  the cap and entropy of the first candidate.}
  \label{fig:dynamics}
\end{figure}

Table~\ref{tab:inside} is discussed in Section~\ref{sec:mechanism}, Table~\ref{tab:robust} in
Section~\ref{sec:robustness}, and Figure~\ref{fig:dynamics} in Section~\ref{sec:budget}. The \QwenLarge{} rows
repeat the \QwenSmall{} pattern: with the reasoning prompt, GRPO raises candidates per sample from
\nCandsQSeventeenBase{} to \nCandsQSeventeenMainFourHundred{} (seed 1: \nCandsQSeventeenMainSOneFourHundred{}) and
P(correct $\mid$ hit) from \nSelectionQSeventeenBase{} to \nSelectionQSeventeenMainFourHundred{}, while the hit
rate of the first candidate moves in opposite directions in the two seeds (\nFirstHitRateQSeventeenMainFourHundred{}
and \nFirstHitRateQSeventeenMainSOneFourHundred{}, base \nFirstHitRateQSeventeenBase{}): more attempts, not better
first attempts.
\begin{table}[tbp]
  \centering
  \caption{Inside one sample on 4-number problems (automatic extraction, version 2): candidates per sample, tokens
  per candidate, hit rate of the first candidate, P(some candidate hits), P(correct $\mid$ hit), P(correct $\mid$
  finished), share cut by the cap; across 256 samples of a problem, distinct candidates and entropy of the first
  candidate; target sensitivity $S$ from the target-swap test.}
  \label{tab:inside}
  \scriptsize\compactpendingtrue
\setlength{\tabcolsep}{2pt}
\begin{tabular}{lrrrrrrrrrr}
\toprule
 & cand. & tok./cand. & 1st hit & P(hit) & P(c$\mid$hit) & P(c$\mid$fin.) & cut & distinct & 1st entropy & $S$ \\
\midrule
\multicolumn{11}{l}{\emph{Reasoning prompt}} \\
Base & \nCandsBase{} & \nTokPerCandBase{} & \nFirstHitRateBase{} & \nPHitBase{} & \nSelectionBase{} & \nCorrFinBase{} & \nTruncSearchBase{} & \nUnionBase{} & \nFirstEntropyBase{} & \nSwapSBaseFour{} \\
Base, T 1.0 & \nCandsBaseTOne{} & \nTokPerCandBaseTOne{} & \nFirstHitRateBaseTOne{} & \nPHitBaseTOne{} & \nSelectionBaseTOne{} & \nCorrFinBaseTOne{} & \nTruncSearchBaseTOne{} & \nUnionBaseTOne{} & \nFirstEntropyBaseTOne{} & -- \\
seed 0, step 50 & \nCandsMainFifty{} & \nTokPerCandMainFifty{} & \nFirstHitRateMainFifty{} & \nPHitMainFifty{} & \nSelectionMainFifty{} & \nCorrFinMainFifty{} & \nTruncSearchMainFifty{} & \nUnionMainFifty{} & \nFirstEntropyMainFifty{} & -- \\
step 200 & \nCandsMainTwoHundred{} & \nTokPerCandMainTwoHundred{} & \nFirstHitRateMainTwoHundred{} & \nPHitMainTwoHundred{} & \nSelectionMainTwoHundred{} & \nCorrFinMainTwoHundred{} & \nTruncSearchMainTwoHundred{} & \nUnionMainTwoHundred{} & \nFirstEntropyMainTwoHundred{} & -- \\
step 400 & \nCandsMainFourHundred{} & \nTokPerCandMainFourHundred{} & \nFirstHitRateMainFourHundred{} & \nPHitMainFourHundred{} & \nSelectionMainFourHundred{} & \nCorrFinMainFourHundred{} & \nTruncSearchMainFourHundred{} & \nUnionMainFourHundred{} & \nFirstEntropyMainFourHundred{} & \nSwapSMainFour{} \\
GRPO seed 1, step 400 & \nCandsMainSOneFourHundred{} & \nTokPerCandMainSOneFourHundred{} & \nFirstHitRateMainSOneFourHundred{} & \nPHitMainSOneFourHundred{} & \nSelectionMainSOneFourHundred{} & \nCorrFinMainSOneFourHundred{} & \nTruncSearchMainSOneFourHundred{} & \nUnionMainSOneFourHundred{} & \nFirstEntropyMainSOneFourHundred{} & \nSwapSMainSOneFour{} \\
GRPO, all seeds, 400 & \nCandsRange{} & -- & \nFirstHitRateRange{} & -- & -- & \nCorrFinRange{} & \nTruncSearchRange{} & -- & -- & -- \\
GRPO seed 2, step 3200 & \nCandsLongSTwoThirtyTwoHundred{} & \nTokPerCandLongSTwoThirtyTwoHundred{} & \nFirstHitRateLongSTwoThirtyTwoHundred{} & \nPHitLongSTwoThirtyTwoHundred{} & \nSelectionLongSTwoThirtyTwoHundred{} & \nCorrFinLongSTwoThirtyTwoHundred{} & \nTruncSearchLongSTwoThirtyTwoHundred{} & \nUnionLongSTwoThirtyTwoHundred{} & \nFirstEntropyLongSTwoThirtyTwoHundred{} & -- \\
GRPO seed 3, step 3200 & \nCandsLongSThreeThirtyTwoHundred{} & \nTokPerCandLongSThreeThirtyTwoHundred{} & \nFirstHitRateLongSThreeThirtyTwoHundred{} & \nPHitLongSThreeThirtyTwoHundred{} & \nSelectionLongSThreeThirtyTwoHundred{} & \nCorrFinLongSThreeThirtyTwoHundred{} & \nTruncSearchLongSThreeThirtyTwoHundred{} & \nUnionLongSThreeThirtyTwoHundred{} & \nFirstEntropyLongSThreeThirtyTwoHundred{} & -- \\
GRPO seed 4, step 3200 & \nCandsLongSFourThirtyTwoHundred{} & \nTokPerCandLongSFourThirtyTwoHundred{} & \nFirstHitRateLongSFourThirtyTwoHundred{} & \nPHitLongSFourThirtyTwoHundred{} & \nSelectionLongSFourThirtyTwoHundred{} & \nCorrFinLongSFourThirtyTwoHundred{} & \nTruncSearchLongSFourThirtyTwoHundred{} & \nUnionLongSFourThirtyTwoHundred{} & \nFirstEntropyLongSFourThirtyTwoHundred{} & -- \\
$\beta$ 0.04, step 400 & \nCandsBetaZeroPtZeroFourFourHundred{} & \nTokPerCandBetaZeroPtZeroFourFourHundred{} & \nFirstHitRateBetaZeroPtZeroFourFourHundred{} & \nPHitBetaZeroPtZeroFourFourHundred{} & \nSelectionBetaZeroPtZeroFourFourHundred{} & \nCorrFinBetaZeroPtZeroFourFourHundred{} & \nTruncSearchBetaZeroPtZeroFourFourHundred{} & \nUnionBetaZeroPtZeroFourFourHundred{} & \nFirstEntropyBetaZeroPtZeroFourFourHundred{} & -- \\
dapo loss, step 400 & \nCandsDapoFourHundred{} & \nTokPerCandDapoFourHundred{} & \nFirstHitRateDapoFourHundred{} & \nPHitDapoFourHundred{} & \nSelectionDapoFourHundred{} & \nCorrFinDapoFourHundred{} & \nTruncSearchDapoFourHundred{} & \nUnionDapoFourHundred{} & \nFirstEntropyDapoFourHundred{} & -- \\
trained at 128 tokens & \nCandsLenOneTwentyEightLOneKFourHundred{} & \nTokPerCandLenOneTwentyEightLOneKFourHundred{} & \nFirstHitRateLenOneTwentyEightLOneKFourHundred{} & \nPHitLenOneTwentyEightLOneKFourHundred{} & \nSelectionLenOneTwentyEightLOneKFourHundred{} & \nCorrFinLenOneTwentyEightLOneKFourHundred{} & \nTruncSearchLenOneTwentyEightLOneKFourHundred{} & \nUnionLenOneTwentyEightLOneKFourHundred{} & \nFirstEntropyLenOneTwentyEightLOneKFourHundred{} & -- \\
trained at 2048 tokens & \nCandsLenTwoKLOneKFourHundred{} & \nTokPerCandLenTwoKLOneKFourHundred{} & \nFirstHitRateLenTwoKLOneKFourHundred{} & \nPHitLenTwoKLOneKFourHundred{} & \nSelectionLenTwoKLOneKFourHundred{} & \nCorrFinLenTwoKLOneKFourHundred{} & \nTruncSearchLenTwoKLOneKFourHundred{} & \nUnionLenTwoKLOneKFourHundred{} & \nFirstEntropyLenTwoKLOneKFourHundred{} & -- \\
Base, persist & \nCandsBasePersist{} & \nTokPerCandBasePersist{} & \nFirstHitRateBasePersist{} & \nPHitBasePersist{} & \nSelectionBasePersist{} & \nCorrFinBasePersist{} & \nTruncSearchBasePersist{} & \nUnionBasePersist{} & \nFirstEntropyBasePersist{} & -- \\
Base, few-shot & \nCandsBaseShot{} & \nTokPerCandBaseShot{} & \nFirstHitRateBaseShot{} & \nPHitBaseShot{} & \nSelectionBaseShot{} & \nCorrFinBaseShot{} & \nTruncSearchBaseShot{} & \nUnionBaseShot{} & \nFirstEntropyBaseShot{} & -- \\
\midrule
\multicolumn{11}{l}{\emph{Answer-only prompt}} \\
Answer-only base & \nCandsDirectBase{} & \nTokPerCandDirectBase{} & \nFirstHitRateDirectBase{} & \nPHitDirectBase{} & \nSelectionDirectBase{} & \nCorrFinDirectBase{} & \nTruncSearchDirectBase{} & \nUnionDirectBase{} & \nFirstEntropyDirectBase{} & \nSwapSDirBaseFour{} \\
Answer-only GRPO, step 400 & \nCandsDirectFourHundred{} & \nTokPerCandDirectFourHundred{} & \nFirstHitRateDirectFourHundred{} & \nPHitDirectFourHundred{} & \nSelectionDirectFourHundred{} & \nCorrFinDirectFourHundred{} & \nTruncSearchDirectFourHundred{} & \nUnionDirectFourHundred{} & \nFirstEntropyDirectFourHundred{} & \nSwapSDirFour{} \\
\midrule
\multicolumn{11}{l}{\emph{Qwen3-1.7B}} \\
Base & \nCandsQSeventeenBase{} & -- & \nFirstHitRateQSeventeenBase{} & \nPHitQSeventeenBase{} & \nSelectionQSeventeenBase{} & \nCorrFinQSeventeenBase{} & \nTruncSearchQSeventeenBase{} & -- & -- & -- \\
GRPO, step 400 & \nCandsQSeventeenMainFourHundred{} & -- & \nFirstHitRateQSeventeenMainFourHundred{} & \nPHitQSeventeenMainFourHundred{} & \nSelectionQSeventeenMainFourHundred{} & \nCorrFinQSeventeenMainFourHundred{} & \nTruncSearchQSeventeenMainFourHundred{} & -- & -- & -- \\
GRPO seed 1, step 400 & \nCandsQSeventeenMainSOneFourHundred{} & -- & \nFirstHitRateQSeventeenMainSOneFourHundred{} & \nPHitQSeventeenMainSOneFourHundred{} & \nSelectionQSeventeenMainSOneFourHundred{} & \nCorrFinQSeventeenMainSOneFourHundred{} & \nTruncSearchQSeventeenMainSOneFourHundred{} & -- & -- & -- \\
Answer-only base (cut at 64 tok.) & \nCandsQSeventeenDirectBase{} & -- & \nFirstHitRateQSeventeenDirectBase{} & \nPHitQSeventeenDirectBase{} & \nSelectionQSeventeenDirectBase{} & \nCorrFinQSeventeenDirectBase{} & \nTruncSearchQSeventeenDirectBase{} & -- & -- & -- \\
Answer-only GRPO, step 400 & \nCandsQSeventeenDirectFourHundred{} & -- & \nFirstHitRateQSeventeenDirectFourHundred{} & \nPHitQSeventeenDirectFourHundred{} & \nSelectionQSeventeenDirectFourHundred{} & \nCorrFinQSeventeenDirectFourHundred{} & \nTruncSearchQSeventeenDirectFourHundred{} & -- & -- & -- \\
\bottomrule
\end{tabular}

\end{table}
\begin{table}[tbp]
  \centering
  \caption{Robustness and controls on 4-number problems (lenient): change in pass@1 and pass@128 against the base at
  the same setting, the certified ranges, and candidates per sample where defined. Single evaluations at $n = 256$
  unless stated; ablations are contrasts against the $\beta = 0$ replicates with a $t$ interval over seeds.}
  \label{tab:robust}
  \scriptsize\compactpendingtrue
\setlength{\tabcolsep}{3pt}
\begin{tabular}{lrrrrr}
\toprule
 & $\Delta$pass@1 & $\Delta$pass@128 & ahead to & behind from & cand. \\
\midrule
\multicolumn{6}{l}{\emph{Token budget}} \\
Evaluated at 2048, seed 0 & \nTDiffOneMainLTwoKFourHundredCapTwoK{} & \nTDiffOneTwentyEightMainLTwoKFourHundredCapTwoK{} & \nTAheadToMainLTwoKFourHundredCapTwoK{} & \nTBehindFromMainLTwoKFourHundredCapTwoK{} & -- \\
Trained at 2048, seed 0 & \nTDiffOneLenTwoKFourHundredCapTwoK{} & \nTDiffOneTwentyEightLenTwoKFourHundredCapTwoK{} & \nTAheadToLenTwoKFourHundredCapTwoK{} & \nTBehindFromLenTwoKFourHundredCapTwoK{} & \nCandsLenTwoKLOneKFourHundred{} \\
Trained at 2048, seed 1 & \nTDiffOneLenTwoKSOneFourHundredCapTwoK{} & \nTDiffOneTwentyEightLenTwoKSOneFourHundredCapTwoK{} & \nTAheadToLenTwoKSOneFourHundredCapTwoK{} & \nTBehindFromLenTwoKSOneFourHundredCapTwoK{} & -- \\
Trained at 128, seed 0, T 0.6 & \nTDiffOneLenOneTwentyEightFourHundredCapOneTwentyEight{} & \nTDiffOneTwentyEightLenOneTwentyEightFourHundredCapOneTwentyEight{} & \nTAheadToLenOneTwentyEightFourHundredCapOneTwentyEight{} & \nTBehindFromLenOneTwentyEightFourHundredCapOneTwentyEight{} & \nCandsLenOneTwentyEightLOneKFourHundred{} \\
Trained at 128, seed 1, T 0.6 & \nTDiffOneLenOneTwentyEightSOneFourHundredCapOneTwentyEight{} & \nTDiffOneTwentyEightLenOneTwentyEightSOneFourHundredCapOneTwentyEight{} & \nTAheadToLenOneTwentyEightSOneFourHundredCapOneTwentyEight{} & \nTBehindFromLenOneTwentyEightSOneFourHundredCapOneTwentyEight{} & -- \\
Trained at 128, seed 0, T 1.0 & \nTDiffOneLenOneTwentyEightTOneFourHundredCapOneTwentyEightTone{} & \nTDiffOneTwentyEightLenOneTwentyEightTOneFourHundredCapOneTwentyEightTone{} & \nTAheadToLenOneTwentyEightTOneFourHundredCapOneTwentyEightTone{} & \nTBehindFromLenOneTwentyEightTOneFourHundredCapOneTwentyEightTone{} & -- \\
Trained at 128, seed 1, T 1.0 & \nTDiffOneLenOneTwentyEightSOneTOneFourHundredCapOneTwentyEightTone{} & \nTDiffOneTwentyEightLenOneTwentyEightSOneTOneFourHundredCapOneTwentyEightTone{} & \nTAheadToLenOneTwentyEightSOneTOneFourHundredCapOneTwentyEightTone{} & \nTBehindFromLenOneTwentyEightSOneTOneFourHundredCapOneTwentyEightTone{} & -- \\
Trained at 256, seed 0 (cut at 256) & -- & \nTrendTwoFiftySixLenTwoFiftySixLOneKFourHundredCutTwoFiftySix{} & -- & -- & -- \\
Trained at 256, seed 1 (cut at 256) & -- & \nTrendTwoFiftySixLenTwoFiftySixSOneLOneKFourHundredCutTwoFiftySix{} & -- & -- & -- \\
Trained at 512, seed 0 (cut at 512) & -- & \nTrendFiveTwelveLenFiveTwelveLOneKFourHundredCutFiveTwelve{} & -- & -- & -- \\
Trained at 512, seed 1 (cut at 512) & -- & \nTrendFiveTwelveLenFiveTwelveSOneLOneKFourHundredCutFiveTwelve{} & -- & -- & -- \\
Trend over training caps (Spearman, p) & -- & \nTrendSpearman{}, $p$ = \nTrendP{} & -- & -- & -- \\
\midrule
\multicolumn{6}{l}{\emph{Loss and knobs (contrast against the main-recipe seeds)}} \\
dapo (length-unbiased) loss & \nAblDapoOneReasonFour{} & \nAblDapoOneTwentyEightReasonFour{} & \multicolumn{2}{l}{\nAblVerdictDapoOneTwentyEightReasonFour{}} & -- \\
$\beta$ 0.01 & \nAblBetaOneOneReasonFour{} & \nAblBetaOneOneTwentyEightReasonFour{} & \multicolumn{2}{l}{\nAblVerdictBetaOneOneTwentyEightReasonFour{}} & -- \\
$\beta$ 0.04 & \nAblBetaFourOneReasonFour{} & \nAblBetaFourOneTwentyEightReasonFour{} & \multicolumn{2}{l}{\nAblVerdictBetaFourOneTwentyEightReasonFour{}} & -- \\
$G$ 4 & \nAblGFourOneReasonFour{} & \nAblGFourOneTwentyEightReasonFour{} & \multicolumn{2}{l}{\nAblVerdictGFourOneTwentyEightReasonFour{}} & -- \\
$G$ 16 & \nAblGSixteenOneReasonFour{} & \nAblGSixteenOneTwentyEightReasonFour{} & \multicolumn{2}{l}{\nAblVerdictGSixteenOneTwentyEightReasonFour{}} & -- \\
\midrule
\multicolumn{6}{l}{\emph{Base decoding (trained model at T 0.6)}} \\
against the base at T 1.0, seed 0 & \nDiffOneMainAdvFour{} & \nDiffOneTwentyEightMainAdvFour{} & \nAheadToMainAdvFour{} & \nBehindFromMainAdvFour{} & -- \\
against the base at T 0.3, seed 0 & \nTDiffOneMainFourHundredVsBaseTzeroThree{} & \nTDiffOneTwentyEightMainFourHundredVsBaseTzeroThree{} & \nTAheadToMainFourHundredVsBaseTzeroThree{} & \nTBehindFromMainFourHundredVsBaseTzeroThree{} & -- \\
against the greedy base, seed 0 & \nTDiffOneMainFourHundredVsBaseGreedy{} & -- & -- & -- & -- \\
base at T 1.2 against base at T 1.0 & \nTDiffOneBaseTOnePtTwoBaseHot{} & \nTDiffOneTwentyEightBaseTOnePtTwoBaseHot{} & \nTAheadToBaseTOnePtTwoBaseHot{} & \nTBehindFromBaseTOnePtTwoBaseHot{} & -- \\
base at T 1.4 against base at T 1.0 & \nTDiffOneBaseTOnePtFourBaseHot{} & \nTDiffOneTwentyEightBaseTOnePtFourBaseHot{} & \nTAheadToBaseTOnePtFourBaseHot{} & \nTBehindFromBaseTOnePtFourBaseHot{} & -- \\
\midrule
\multicolumn{6}{l}{\emph{Prompt (base model, against the reasoning prompt)}} \\
persist prompt & \nTDiffOneBasePersistBaseControls{} & \nTDiffOneTwentyEightBasePersistBaseControls{} & \nTAheadToBasePersistBaseControls{} & \nTBehindFromBasePersistBaseControls{} & \nCandsBasePersist{} \\
few-shot prompt & \nTDiffOneBaseShotBaseControls{} & \nTDiffOneTwentyEightBaseShotBaseControls{} & \nTAheadToBaseShotBaseControls{} & \nTBehindFromBaseShotBaseControls{} & \nCandsBaseShot{} \\
reason weights, answer-only prompt: lift & \multicolumn{2}{l}{\nLiftOwnSingleMainAsdirectLOneKFourHundred{} \nLiftOwnSingleMainAsdirectLOneKFourHundredCI{}} & \multicolumn{3}{l}{answer-only base \nLiftOwnSingleDirectBase{}} \\
\midrule
\multicolumn{6}{l}{\emph{Answer-only knobs (R12, against the answer-only base)}} \\
$\beta$ 0.04 & \nTDiffOneDirectBetaZeroPtZeroFourFourHundredDirectSingle{} & \nTDiffOneTwentyEightDirectBetaZeroPtZeroFourFourHundredDirectSingle{} & \nTAheadToDirectBetaZeroPtZeroFourFourHundredDirectSingle{} & \nTBehindFromDirectBetaZeroPtZeroFourFourHundredDirectSingle{} & -- \\
$\beta$ 0.16 & \nTDiffOneDirectBetaZeroPtSixteenFourHundredDirectSingle{} & \nTDiffOneTwentyEightDirectBetaZeroPtSixteenFourHundredDirectSingle{} & \nTAheadToDirectBetaZeroPtSixteenFourHundredDirectSingle{} & \nTBehindFromDirectBetaZeroPtSixteenFourHundredDirectSingle{} & -- \\
$G$ 4 & \nTDiffOneDirectGFourFourHundredDirectSingle{} & \nTDiffOneTwentyEightDirectGFourFourHundredDirectSingle{} & \nTAheadToDirectGFourFourHundredDirectSingle{} & \nTBehindFromDirectGFourFourHundredDirectSingle{} & -- \\
$G$ 32, 1024 rollouts & \nTDiffOneDirectGThirtyTwoRTenTwentyFourFourHundredDirectSingle{} & \nTDiffOneTwentyEightDirectGThirtyTwoRTenTwentyFourFourHundredDirectSingle{} & \nTAheadToDirectGThirtyTwoRTenTwentyFourFourHundredDirectSingle{} & \nTBehindFromDirectGThirtyTwoRTenTwentyFourFourHundredDirectSingle{} & -- \\
\midrule
\multicolumn{6}{l}{\emph{Model size (Qwen3-1.7B, against its own base)}} \\
reasoning prompt, step 400 & \nTDiffOneQSeventeenMainFourHundredQReason{} & \nTDiffOneTwentyEightQSeventeenMainFourHundredQReason{} & \nTAheadToQSeventeenMainFourHundredQReason{} & \nTBehindFromQSeventeenMainFourHundredQReason{} & -- \\
answer-only prompt, step 400 & \nTDiffOneQSeventeenDirectFourHundredQDirect{} & \nTDiffOneTwentyEightQSeventeenDirectFourHundredQDirect{} & \nTAheadToQSeventeenDirectFourHundredQDirect{} & \nTBehindFromQSeventeenDirectFourHundredQDirect{} & -- \\
\bottomrule
\end{tabular}

\end{table}

\section{Statistical protocol and noise budget}
\label{app:stats}
Each pass@k is the unbiased estimator over $n$ samples; a model is compared with the base on the same problems, the
difference is bootstrapped over problems within strata, and the band over $k$ is simultaneous (the sup-$t$
construction over the $k$ grid). Each complete set of evaluation seeds is pooled once. Table~\ref{tab:stats}
reports the dispersion of pass@1 and pass@128 across evaluation seeds for the base and the trained models, the
between-training-seed dispersion, the bootstrap standard error at each $k$, a test that evaluation seeds behave
as independent draws, and the nine confirmatory endpoints fixed before the data with their Holm-adjusted
$p$-values over training seeds. Statements are made at $k \le n/2$; the sensitivity of the certified ranges to
the band level and to equal $n$ on both sides is reported in the same table.
\begin{table}[tbp]
  \centering
  \caption{Confirmatory endpoints (seed-level $t$ tests with a Holm correction) and the dispersion of pass@k across
  evaluation seeds and training seeds.}
  \label{tab:stats}
  \scriptsize\compactpendingtrue
\setlength{\tabcolsep}{3pt}
\begin{tabular}{lrlrr}
\toprule
endpoint (4-number, lenient) & $S$ & seed mean [seed-level CI] & $p$ & Holm $p$ \\
\midrule
reason: pass@1 - base, T 0.6 & \nConfReasonPassOneS{} & \nConfReasonPassOne{} \nConfReasonPassOneCI{} & \nConfReasonPassOneP{} & \nConfReasonPassOneHolm{} \\
reason: pass@128 - base, T 0.6 & \nConfReasonOneTwentyEightS{} & \nConfReasonOneTwentyEight{} \nConfReasonOneTwentyEightCI{} & \nConfReasonOneTwentyEightP{} & \nConfReasonOneTwentyEightHolm{} \\
reason: pass@128 - base, T 1.0 & \nConfReasonOneTwentyEightTOneS{} & \nConfReasonOneTwentyEightTOne{} \nConfReasonOneTwentyEightTOneCI{} & \nConfReasonOneTwentyEightTOneP{} & \nConfReasonOneTwentyEightTOneHolm{} \\
reason: pass@512 - base, T 1.0, pooled & \nConfReasonFiveTwelveTOneS{} & \nConfReasonFiveTwelveTOne{} \nConfReasonFiveTwelveTOneCI{} & \nConfReasonFiveTwelveTOneP{} & \nConfReasonFiveTwelveTOneHolm{} \\
reason: late change pass@128, T 0.6 & \nConfReasonLateS{} & \nConfReasonLate{} \nConfReasonLateCI{} & \nConfReasonLateP{} & \nConfReasonLateHolm{} \\
direct: pass@1 - base, T 0.6 & \nConfDirectPassOneS{} & \nConfDirectPassOne{} \nConfDirectPassOneCI{} & \nConfDirectPassOneP{} & \nConfDirectPassOneHolm{} \\
direct: pass@128 - base, T 0.6 & \nConfDirectOneTwentyEightS{} & \nConfDirectOneTwentyEight{} \nConfDirectOneTwentyEightCI{} & \nConfDirectOneTwentyEightP{} & \nConfDirectOneTwentyEightHolm{} \\
direct: pass@128 - base, T 1.0 & \nConfDirectOneTwentyEightTOneS{} & \nConfDirectOneTwentyEightTOne{} \nConfDirectOneTwentyEightTOneCI{} & \nConfDirectOneTwentyEightTOneP{} & \nConfDirectOneTwentyEightTOneHolm{} \\
direct: late change pass@128, T 0.6 & \nConfDirectLateS{} & \nConfDirectLate{} \nConfDirectLateCI{} & \nConfDirectLateP{} & \nConfDirectLateHolm{} \\
\midrule
eval-seed dispersion (pooled tag, 4-number) & & ratio strict / lenient & $p$ strict & $p$ lenient \\
\midrule
base-n2048 &  & \nDispRatioBaseNTwentyFortyEightFourStr{} / \nDispRatioBaseNTwentyFortyEightFour{} & \nDispPBaseNTwentyFortyEightFourStr{} & \nDispPBaseNTwentyFortyEightFour{} \\
main-400-n2048 &  & \nDispRatioMainFourHundredNTwentyFortyEightFourStr{} / \nDispRatioMainFourHundredNTwentyFortyEightFour{} & \nDispPMainFourHundredNTwentyFortyEightFourStr{} & \nDispPMainFourHundredNTwentyFortyEightFour{} \\
direct-base-n2048 &  & \nDispRatioDirectBaseNTwentyFortyEightFourStr{} / \nDispRatioDirectBaseNTwentyFortyEightFour{} & \nDispPDirectBaseNTwentyFortyEightFourStr{} & \nDispPDirectBaseNTwentyFortyEightFour{} \\
direct-400-n2048 &  & \nDispRatioDirectFourHundredNTwentyFortyEightFourStr{} / \nDispRatioDirectFourHundredNTwentyFortyEightFour{} & \nDispPDirectFourHundredNTwentyFortyEightFourStr{} & \nDispPDirectFourHundredNTwentyFortyEightFour{} \\
base-t1-n2048 &  & \nDispRatioBaseTOneNTwentyFortyEightFourStr{} / \nDispRatioBaseTOneNTwentyFortyEightFour{} & \nDispPBaseTOneNTwentyFortyEightFourStr{} & \nDispPBaseTOneNTwentyFortyEightFour{} \\
main-s1-400-n2048 &  & \nDispRatioMainSOneFourHundredNTwentyFortyEightFourStr{} / \nDispRatioMainSOneFourHundredNTwentyFortyEightFour{} & \nDispPMainSOneFourHundredNTwentyFortyEightFourStr{} & \nDispPMainSOneFourHundredNTwentyFortyEightFour{} \\
direct-s1-400-n2048 &  & \nDispRatioDirectSOneFourHundredNTwentyFortyEightFourStr{} / \nDispRatioDirectSOneFourHundredNTwentyFortyEightFour{} & \nDispPDirectSOneFourHundredNTwentyFortyEightFourStr{} & \nDispPDirectSOneFourHundredNTwentyFortyEightFour{} \\
\bottomrule
\end{tabular}

\end{table}

\section{A trace pair}
\label{app:trace}
Figure~\ref{fig:trace} shows a median-length base sample and a correct trained sample on one 4-number problem that
the base solves in a few of the 256 samples and the step-400 model in about half. The base sample keeps a fixed
format, evaluates each expression correctly, and ends by declaring a hit on an expression that drops two of the
four numbers. The trained sample tries candidates faster, in one line each, and answers only when a candidate over
all four numbers equals the target.

The repository's trace-pair file (\texttt{release/qualitative/trace\_pairs.md}) contains \nTpProblems{} problems from
three groups of the split, defined by how often each model solves a problem in its 256 samples (base never, trained
model often; both often; base sometimes, trained model never) and not drawn in proportion to the groups' sizes, with
two random completions of each model per problem. In these \nTpCompletions{} completions per model the trained model
behaves as in the figure: it tries more candidates and answers only with one that reaches the target. Its median is
\nTpMainCandsMed{} candidates per completion (at most \nTpMainCandsMax{}) against the base's \nTpBaseCandsMed{} (at
most \nTpBaseCandsMax{}), a gap that comes from the first and third groups; on the problems both often solve the two
differ little. Each of its \nTpMainCorrect{} correct completions answers with the first candidate that reaches the
target, and none of its completions answers wrongly; the other \nTpMainTrunc{} are cut at the token cap without an
answer, \nTpMainTruncHit{} of them after a candidate had already reached the target. The base answers correctly in
\nTpBaseCorrect{} completions and wrongly in \nTpBaseWrong{} (a wrong value, a malformed expression or the wrong
numbers); \nTpBaseStopped{} of its \nTpBaseNoAns{} completions without an answer end before the cap. On the
\nTpOnlyBaseProblems{} problems of the third group none of the base's completions here is correct, and all
\nTpOnlyBaseMainTrunc{} trained completions are cut at the cap after \nTpOnlyBaseCandsMin{} to \nTpOnlyBaseCandsMax{}
candidates.
\begin{figure}[tbp]
  \input{generated/trace_pair}
  \caption{A base sample and a trained sample on the same problem (numbers and target in the generated file's
  provenance comment; the base sample is abridged in the middle).}
  \label{fig:trace}
\end{figure}

\section{Extractor validation}
\label{app:extractor}
The candidate extractor reads every arithmetic expression over the given numbers that a trace evaluates. Version 1
matched expressions using a fixed grammar. Version 2 adds the forms the trained models use (chained equalities,
expressions written across lines, a value stated before its expression). The main text's candidate-level numbers use
this version. Table~\ref{tab:extractor} gives the candidate-level numbers under both versions, the sensitivity of the
format / persistence / proposal split to the extractor's measured recall, and the validation on hand-labelled traces.
Two annotators labelled \nAnnTracesBase{} base and \nAnnTracesMain{} trained traces (GRPO seed 0, step 400), shuffled
and unmarked. Following a written guide, each worked alone, without the extractor's output. They then resolved
their differences into one adjudicated sheet. The sheet lists each trace's full expressions and, in a separate column, its
chains of partial steps. Against both together, version 2 has precision / recall \nAnnPrecBase{} / \nAnnRecBase{} on
the base traces (\nAnnRefCandsBase{} labelled items) and \nAnnPrecMain{} / \nAnnRecMain{} on the trained traces
(\nAnnRefCandsMain{}). Against the full expressions alone, version 1 has \nAnnPrecBaseVOne{} / \nAnnRecBaseVOne{} on
the base traces (\nAnnRefCandsBaseVOne{}) and \nAnnPrecMainVOne{} / \nAnnRecMainVOne{} on the trained traces
(\nAnnRefCandsMainVOne{}). Between the two annotators, candidate-set $F_1$ is \nAnnCandFOne{}, and Cohen's $\kappa$
is \nAnnKappaAnyHit{} on whether a trace reaches the target and \nAnnKappaMTwo{} on whether it tries at least two
candidates. Their lowest $\kappa$, \nAnnKappaFalseSucc{}, is on whether a trace claims a success it does not have.
The extractor's false-success flag fires only when a trace states the target as a number after a candidate whose
value is not the target. It finds \nAnnFalseSuccExt{} of the \nAnnFalseSuccRef{} traces the adjudicated sheet marks
($\kappa$ \nAnnKappaFalseSuccExt{} between flag and sheet). Only numbers in this validation use that flag.
\begin{table}[tbp]
  \centering
  \caption{Extractor v1 against v2, sensitivity of the split to recall, and validation on hand-labelled traces.}
  \label{tab:extractor}
  \footnotesize\compactpendingtrue
\setlength{\tabcolsep}{3pt}
\begin{tabular}{llrrrrr}
\toprule
 & extractor & cand. & 1st hit & P(hit) & no cand. & P(c$\mid$fin.) \\
\midrule
Base & v1 & \nCandsBaseVOne{} & \nFirstHitRateBaseVOne{} & \nPHitBaseVOne{} & \nNoCandBaseVOne{} & \nCorrFinBaseVOne{} \\
 & v2 & \nCandsBase{} & \nFirstHitRateBase{} & \nPHitBase{} & \nNoCandBase{} & \nCorrFinBase{} \\
GRPO seed 0, step 400 & v1 & \nCandsMainFourHundredVOne{} & \nFirstHitRateMainFourHundredVOne{} & \nPHitMainFourHundredVOne{} & \nNoCandMainFourHundredVOne{} & \nCorrFinMainFourHundredVOne{} \\
 & v2 & \nCandsMainFourHundred{} & \nFirstHitRateMainFourHundred{} & \nPHitMainFourHundred{} & \nNoCandMainFourHundred{} & \nCorrFinMainFourHundred{} \\
GRPO seed 1, step 400 & v1 & \nCandsMainSOneFourHundredVOne{} & \nFirstHitRateMainSOneFourHundredVOne{} & \nPHitMainSOneFourHundredVOne{} & \nNoCandMainSOneFourHundredVOne{} & \nCorrFinMainSOneFourHundredVOne{} \\
 & v2 & \nCandsMainSOneFourHundred{} & \nFirstHitRateMainSOneFourHundred{} & \nPHitMainSOneFourHundred{} & \nNoCandMainSOneFourHundred{} & \nCorrFinMainSOneFourHundred{} \\
Answer-only GRPO, step 400 & v1 & \nCandsDirectFourHundredVOne{} & \nFirstHitRateDirectFourHundredVOne{} & \nPHitDirectFourHundredVOne{} & \nNoCandDirectFourHundredVOne{} & \nCorrFinDirectFourHundredVOne{} \\
 & v2 & \nCandsDirectFourHundred{} & \nFirstHitRateDirectFourHundred{} & \nPHitDirectFourHundred{} & \nNoCandDirectFourHundred{} & \nCorrFinDirectFourHundred{} \\
\midrule
precision / recall, base traces & v1 & \multicolumn{5}{l}{\nAnnPrecBaseVOne{} / \nAnnRecBaseVOne{} (\nAnnRefCandsBaseVOne{} hand-labelled candidates, \nAnnTracesBase{} traces)} \\
 & v2 & \multicolumn{5}{l}{\nAnnPrecBase{} / \nAnnRecBase{} (\nAnnRefCandsBase{} incl.\ step chains)} \\
precision / recall, trained traces & v1 & \multicolumn{5}{l}{\nAnnPrecMainVOne{} / \nAnnRecMainVOne{} (\nAnnRefCandsMainVOne{} hand-labelled candidates, \nAnnTracesMain{} traces)} \\
 & v2 & \multicolumn{5}{l}{\nAnnPrecMain{} / \nAnnRecMain{} (\nAnnRefCandsMain{} incl.\ step chains)} \\
Cohen's $\kappa$, two annotators & \multicolumn{6}{l}{any hit \nAnnKappaAnyHit{}, false success \nAnnKappaFalseSucc{}, $\ge$2 cand.\ \nAnnKappaMTwo{}; candidate-set $F_1$ \nAnnCandFOne{}} \\
\bottomrule
\end{tabular}

\end{table}

\section{Training curves, temperature, base likelihood and hyperparameters}
\label{app:training}
\begin{figure}[tbp]
  \centering
  \includegraphics[width=\figwidth]{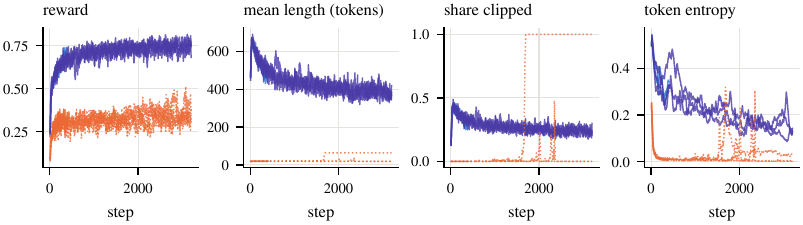}
  \caption{Training curves: reward, outcome shares, completion length, clipped ratio and entropy against the
  training step.}
  \label{fig:training}
\end{figure}

\begin{figure}[tbp]
  \centering
  \includegraphics[width=\figwidth]{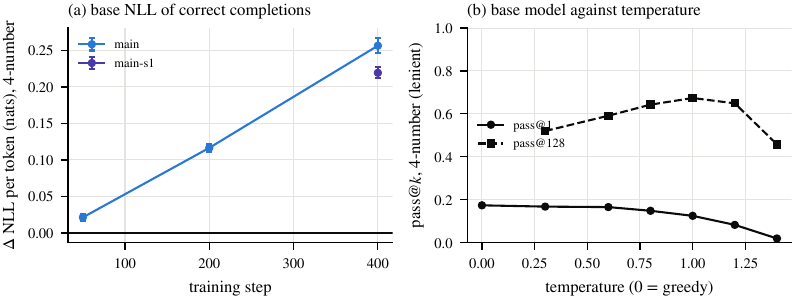}
  \caption{Left: the base model's negative log-likelihood of the trained models' correct completions against the
  training step, relative to the base's own correct completions on the problems both solved. Right: pass@k of the
  base against its sampling temperature.}
  \label{fig:nlltemp}
\end{figure}

Figure~\ref{fig:training} shows reward, outcome shares, completion length, clipped ratio and entropy against the
training step for the reasoning, answer-only, KL, cap, DAPO and \QwenLarge{} runs. Figure~\ref{fig:nlltemp} shows the
base model's per-token negative log-likelihood of the trained models' correct completions against the training step,
relative to the base's own correct completions on the problems both solved. It also shows pass@k of the base against
its sampling temperature in both directions. Hyperparameters: learning rate $10^{-6}$, $G = 8$, 256 rollouts per step
(32 prompts), rollout temperature \cTrainT{}, clip $\epsilon = \cEps$, no KL unless stated, 400 steps (3200 for the
long runs), checkpoint every 50 steps (200 for the long and cap runs), micro-batch 8, bf16 training with fp32 master
weights, vLLM rollouts with a 1024-token completion cap (64, 128, 256, 512 or 2048). Evaluation: temperature
\cEvalT{}, top-$p$ \cEvalTopP{}, no top-$k$, $n = 256$ per seed. Compute: all runs and evaluations used eight
A100-40GB GPUs on one server, about \cGpuHours{} GPU-hours in total.

\end{document}